\documentclass[11pt]{article}

\usepackage[T1]{fontenc}
\usepackage[margin=1in]{geometry}
\usepackage{amsmath,amssymb,amsthm,mathtools,bm}
\usepackage{physics}

\renewcommand{\abs}[1]{\lvert #1\rvert}
\usepackage{enumitem}
\usepackage{booktabs}
\usepackage{array}
\usepackage{graphicx}
\usepackage{placeins}
\usepackage{pgfplots}
\usepgfplotslibrary{groupplots}
\usetikzlibrary{calc}
\pgfplotsset{compat=1.17}
\usepackage{xcolor}
\usepackage{microtype}
\usepackage{subfiles}
\usepackage[round,authoryear]{natbib}
\usepackage{hyperref}
\usepackage{setspace}

\newtheorem{theorem}{Theorem}[section]
\newtheorem{proposition}[theorem]{Proposition}
\newtheorem{lemma}[theorem]{Lemma}

\theoremstyle{definition}

\newtheorem{assumption}[theorem]{Assumption}
\theoremstyle{remark}
\newtheorem{remark}[theorem]{Remark}
\newtheorem{example}[theorem]{Example}

\newenvironment{keywords}{\par\medskip\noindent\textbf{Keywords: }}{\par\medskip}

\newcommand{\R}{\mathbb R}
\newcommand{\E}{\mathbb E}

\newcommand{\cX}{\mathcal X}
\newcommand{\cC}{\mathcal C}
\newcommand{\argmin}{\operatorname*{argmin}}

\newcommand{\clip}{\operatorname{clip}}
\newcolumntype{Y}[1]{>{\raggedright\arraybackslash}p{#1}}
\newcommand{\jointcl}{\text{SHARE}}
\newcommand{\CL}{\text{CL}}
\newcommand{\RCL}{\text{R}}

\hypersetup{
  colorlinks=true,
  citecolor=blue,
  linkcolor=blue,
  urlcolor=blue,
  pdftitle={Shared Representation Learning for Contrastive and Ranking Objectives: Population Targets and Minimax-Optimal Transfer},
  pdfauthor={Ryumei Nakada, Tianxi Cai},
  pdfsubject={Population targets, ranking mismatch, shared-representation transfer, and minimax estimation},
  pdfkeywords={contrastive learning, Plackett--Luce, log density ratio, ranking mismatch, representation transfer}
}

\title{Shared Representation Learning for Contrastive and Ranking Objectives: Population Targets and Minimax-Optimal Transfer}
\author{Ryumei Nakada$^{1}$, Tianxi Cai$^{1,2}$\bigskip \\
\small $^1$Department of Biostatistics, Harvard T.H. Chan School of Public Health \\
\small $^2$Department of Biomedical Informatics, Harvard Medical School
}
\date{December 15, 2026}

\begin{document}
\raggedbottom
\setlength{\emergencystretch}{3em}
\maketitle

\begin{abstract}
Contrastive learning has been successful in learning representations by comparing positive and negative samples. In many applications, positive samples also exhibit an order of relevance, which motivates contrastive learning methods that incorporate ranking information. 
However, ranking information may be available for only a small fraction of the training data, raising the complementary question of whether and how contrastive learning on the remaining data can improve ranking performance.
In this paper, we first characterize the population orderings induced by the two objectives and show that they need not agree, even when the two population scores share the same underlying features. Consequently, increasing the amount of contrastive training data alone cannot necessarily eliminate the C-index gap. On the other hand, we show that such data can still be useful for learning the features needed for ranking. Based on this insight, we propose SHared representations for contrastive And Ranking Estimation (\jointcl{}), which learns shared representations with task-specific heads. Under suitable conditions on the shared representations and sample sizes, we show that \jointcl{} achieves a faster C-index convergence rate than ranking-only estimation when ranking data are scarce relative to contrastive data, and further establish its minimax optimality up to logarithmic factors. We examine the benefits of incorporating contrastive training data through synthetic experiments and analyses of association results from the NHGRI-EBI GWAS Catalog and the Million Veteran Program.
\end{abstract}


\clearpage
\newpage

\setstretch{1.8}

\section{Introduction}
\label{sec:introduction}

Contrastive learning has become a widely used approach to representation learning by comparing positive and negative samples \citep{oord2018representation,khosla2020supervised}. For example, it has improved visual representations for image classification \citep{chen2020simple} and sentence embeddings for semantic similarity in natural language processing \citep{gao2021simcse}. Contrastive objectives have also been used to align image and text representations \citep{radford2021clip} and to combine structured clinical codes with notes in electronic health records \citep{cai2026ehrcontrastive}.
More recently, contrastive objectives that incorporate ranked or ordinal relationships among positive samples have also been proposed \citep{hoffmann2022rince,zha2023rnc,pitawela2025cloc,lee2026conord}. Contrastive learning compares positive and background candidates, while ranking-based contrastive learning also uses the relative order among positives. Such ranking information is useful when positive samples differ in their relevance to an anchor.

However, obtaining ranking information may require additional measurements or annotations beyond those needed to identify positive samples. In such settings, we may have access to a large number of positive samples without knowing their relative order. Incorporating these samples may improve ranking performance when only a small number of training observations carry ranking information. A difficulty in incorporating such samples is that the ordering learned by distinguishing positive samples from background samples may differ from the desired ordering among positive samples. This raises two questions: what information about ranking can be learned from contrastive supervision without ranking labels, and how can such information be used to improve ranking when the two objectives favor different orderings?

\begin{figure}[!t]
\centering
\includegraphics[width=\textwidth]{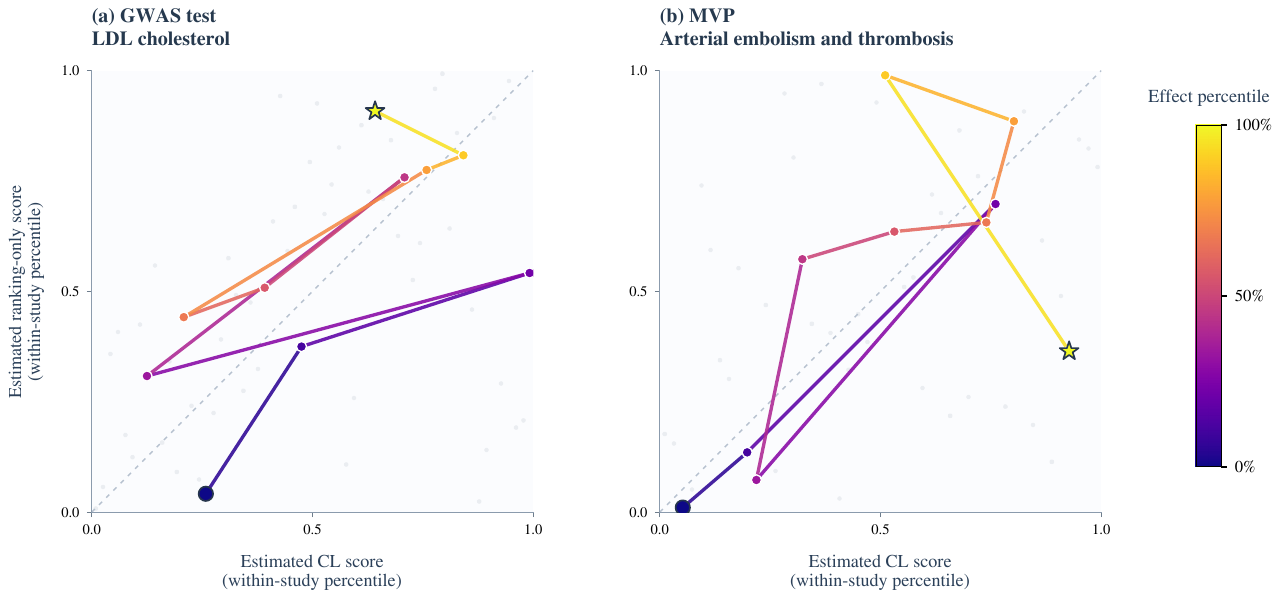}
\caption{Estimated orderings from the contrastive and ranking-only estimators for selected study--trait pairs. \textbf{(a)} LDL cholesterol in the test split of the GWAS Catalog. \textbf{(b)} Arterial embolism and thrombosis in MVP. The horizontal and vertical coordinates are within-study--trait percentiles of the contrastive and ranking-only scores, respectively, averaged over ten replications. Gray points show all reported SNPs for each study--trait pair. The colored path connects ten SNPs sampled across the observed effect-magnitude order, from lower to higher effects. The study--trait pairs were selected from exploratory plots for illustration.}
\label{fig:observation-reductions}
\end{figure}

In genome-wide association studies (GWAS), published associations for a given study–trait pair identify a set of single-nucleotide polymorphisms (SNPs), which can be ordered by the magnitude of their estimated effects, such as the absolute regression coefficient $\abs{\beta}$ or the absolute log odds ratio $\abs{\log(\mathrm{OR})}$ \citep{cerezo2025gwascatalog}. Whether a variant is reported depends on its detectability, which is affected by allele frequency, effect size, sample size, and study design \citep{sham2014statistical}. A variant with a larger effect may be less likely to be reported than one with a smaller effect. Thus, a score distinguishing reported from background variants need not recover their effect-magnitude ordering. Figure~\ref{fig:observation-reductions} illustrates the difference between the orderings induced by the contrastive and ranking-only estimators for selected study--trait pairs in the test split of the GWAS Catalog and in the Million Veteran Program (MVP). Nevertheless, reported associations without effect-size information may still provide valuable information about the underlying relationships between genetic variants and traits that can be exploited for ranking.

To study this problem, we consider two types of training data, both of which contain sets of reported candidates for given anchors. One type also contains sampled background candidates, while the other contains the observed order among the reported candidates. We study a contrastive loss for distinguishing reported candidates from background candidates and a ranking loss for learning the order among reported candidates. We first characterize the population scores induced by the two losses and the conditions under which their orderings agree. While the contrastive loss identifies a centered reported-to-background log density-ratio index, we show that the population minimizer of the ranking loss preserves the latent utility ordering under an additive random-utility model with general error distributions. The Plackett--Luce (PL) model corresponds to the special case of standard Gumbel errors. We derive explicit expressions for the population ranking gaps incurred by using either score for the other objective. In particular, disagreement between the two population orderings can yield a strictly positive population C-index gap. Under our estimation conditions, a positive C-index gap persists as the contrastive sample size increases if the two scores reverse the order of a set of pairs of positive probability. Conversely, even with unlimited ranking data, the ranking population score need not be optimal for distinguishing reported candidates from background candidates.

Despite the potential disagreement between the two population orderings, the features needed to distinguish reported candidates from background candidates may also be useful for ranking the reported candidates. Indeed, we show that the two orderings can conflict even when the corresponding population scores admit exact representations with common anchor and candidate features. In this case, no single scalar score can satisfy both orderings. Thus, although the contrastive population score itself may be unsuitable for ranking, its underlying feature representation may be informative for ranking. Based on this observation, we propose SHared representations for contrastive And Ranking Estimation (\jointcl{}), which learns common features from both types of training data and uses task-specific heads for the two objectives. When the contrastive population score identifies the feature directions needed for ranking, additional contrastive training data can help estimate these features without additional ranking labels.

We establish convergence rates for estimation of the ranking population score and, under a regularity condition on pairwise preference probabilities, for the observed-order C-index. Assuming smooth low-dimensional factor representations of the two population scores and that the contrastive population score identifies the shared feature directions needed for ranking, we establish error bounds for sample-weighted \jointcl{}. Let $n_{\CL}$ and $n_{\RCL}$ denote the numbers of contrastive and ranking training rows, respectively. The nonparametric term in the error bound for \jointcl{} depends on the combined sample size $n_{\CL}+n_{\RCL}$ rather than $n_{\RCL}$ as in ranking-only estimation, while the finite-dimensional term associated with estimating the ranking-specific head depends on $n_{\RCL}$. Our results thus distinguish the information needed to learn the underlying representations from that needed to learn the desired ordering. Our error bound for \jointcl{} does not require agreement between the two population orderings and depends on the strength with which contrastive supervision identifies the shared feature directions. When ranking supervision is scarce relative to
contrastive supervision, the resulting C-index
convergence rate for \jointcl{} can be substantially
faster than that for ranking-only estimation.
We further establish matching minimax lower bounds,
showing that \jointcl{} attains the optimal convergence
rate up to logarithmic factors under suitable
structural and sample-size conditions.

We conduct simulation studies to examine the consequences of
disagreement between the two population orderings,
misspecification of the shared factor structure, and the benefit
of incorporating contrastive training data for ranking.
In real data applications, we use data from the
NHGRI--EBI GWAS Catalog \citep{cerezo2025gwascatalog}
to evaluate the ability of the proposed method
to rank genetic associations by effect magnitude
while distinguishing reported associations from
background associations. We further assess the
extent to which incorporating contrastive training
data improves ranking performance when ranking
supervision is limited, and evaluate the
generalizability of the learned representations
using independent data from MVP.

\subsection{Related Work}
\label{subsec:related-work}

\paragraph{Contrastive learning.}
Theoretical studies of contrastive learning have analyzed downstream classification under latent-class models \citep{saunshi2019theoreticalcontrastive} and feature learning based on data augmentation \citep{wen2021featurelearning,ji2023power} and multimodal observations \citep{nakada2023multimodal}. More recently, \citet{oko2025contrastivepretraining} studied the approximate sufficiency of representations learned from paired image--text data for downstream tasks, while \citet{linmei2025contrastive} studied this property for contrastive learning based on data augmentation. \citet{li2026contrastiveconsistency} established consistency with respect to an AUC-type retrieval criterion and derived generalization bounds for contrastive losses.

Contrastive learning is closely related to noise-contrastive estimation (NCE), which estimates parameters of probabilistic models by distinguishing observations from samples drawn from a noise distribution using their density ratio \citep{gutmann2010nce,gutmann2012nce}.
\citet{macollins2018conditionalnce} studied NCE for conditional models, including a ranking formulation that identifies an observed sample among noise samples. This formulation is closely related to the contrastive loss considered in this paper \citep{singh2024rnce,olmin2024ncecd}. Unlike ranking among positive candidates, the ranking formulation in NCE concerns the relative likelihood of a candidate being drawn from the data rather than the noise distribution. This distinction is central to our characterization of the two population targets.

\paragraph{Ranking-based contrastive learning.}
Several contrastive learning methods incorporate the relative relevance of positive samples into the learning objective. \citet{hoffmann2022rince} extended the InfoNCE loss to incorporate ranked positive samples, while \citet{zha2023rnc} proposed Rank-N-Contrast to learn representations that reflect distances between response labels. Related methods have also been proposed for ordinal classification and contrastive order learning \citep{pitawela2025cloc,lee2026conord}. In particular, \citet{zha2023rnc} established a tight lower bound for the Rank-N-Contrast batch loss and showed that feature similarities within a batch are ordered according to response-label distances when the loss is sufficiently close to this bound. They further studied generalization bounds for downstream regression with ordered representations. While these methods exploit ranking information to learn representations, we study the complementary problem of exploiting contrastive training data without ranking information to improve ranking. In particular, we characterize when the population orderings induced by contrastive and ranking losses disagree and how the two sources of supervision can nevertheless be combined.

\paragraph{Learning to rank.}
The ranking loss considered in this paper is related to the likelihood under the PL model \citep{luce1959individual,plackett1975analysis} and to the listwise loss studied by \citet{xia2008listwise}. Under an order-preserving permutation law, \citet{xia2008listwise} established consistency of the listwise likelihood loss with respect to the 0-1 loss on permutations. \citet{nguyen2022topkchoice} studied top-$K$ recovery from choice data and showed that maximum likelihood under the multinomial logit model and the choice-based Borda count produce the same asymptotic top-$K$ estimate under their sampling design, even when the multinomial logit model is misspecified. There is also a line of work on rank-based estimation in semiparametric transformation models that does not require specifying the monotone transformation or the full error distribution \citep{han1987maximum,chen2002rank}. We characterize the population minimizer of a listwise ranking loss across randomly sampled candidate sets under an additive random-utility model with general error distributions, and establish minimax C-index rates for ranking with and without additional contrastive training data.

\paragraph{Multitask representation learning.}
Multitask learning uses data from related tasks to learn shared representations and task-specific predictors \citep{maurer2016multitask,collins2024multitask}. \citet{tripuraneni2020transfer} studied how task diversity affects transfer to a new task, and \citet{du2021fewshot} showed how shared representations can reduce the number of labeled samples needed for a target task. In the context of knowledge graph learning, \citet{liu2024renki} considered shared entity embeddings in score functions for multiple relation types. More recent theoretical work has established optimistic rates for multitask representation learning \citep{watkins2023optimistic} and fast-rate generalization bounds for multitask and meta-learning with unequal sample sizes \citep{zakerinia2025fast}. Our work studies representation transfer between two distinct supervision mechanisms that may induce conflicting population orderings. We characterize the feature identification conditions under which such transfer is beneficial and establish matching upper and lower bounds for the C-index with unequal amounts of contrastive and ranking supervision.

\section{Contrastive and Ranking Objectives}
\label{sec:model}

We introduce the observation model and the two learning objectives, characterize their population targets, and examine the implications of disagreement between the two population orderings for ranking and reported–background discrimination.

\subsection{Observation Model}
For each anchor $X\in\cX$, we consider $K$ reported candidates and their observed order. Let $C_{[1]},\ldots,C_{[K]}\in\cC$ denote the candidates in decreasing order of observed rank, and let $C_1,\ldots,C_K$ denote the same candidate occurrences before ranking. Given $(X,K)=(x,k)$, suppose $2\leq k\leq K_{\max}<\infty$ and
\begin{align*}
C_1,\ldots,C_k\overset{\mathrm{i.i.d.}}{\sim}P_x^+,
\end{align*}
where $P_x^+$ does not depend on $k$. Candidate values may repeat, with occurrences distinguished by their positions in the row. Conditional on $K$, let $I$ be uniform on $\{1,\ldots,K\}$ and independent of all other variables, and write $C^+:=C_{[I]}$.

We assume that the observed order among the reported candidates is generated by an additive random-utility model.

\begin{assumption}[Random-Utility Ranking]
\label{ass:rankcl-random-utility}
For each row, there are ranking-generating variables $T_1,\ldots,T_K$ satisfying
\begin{align}
h_X(T_j)=r_0(X,C_j)+\varepsilon_j,\qquad j=1,\ldots,K, \label{eq:rankcl-observed-order-rum}
\end{align}
where $h_x$ is strictly increasing, and $r_0$ is bounded on the reported-candidate support with
\begin{align}
\E\{r_0(X,C^+)\mid X=x\}=0\quad\text{for almost every }x. \label{eq:rum-utility-centering}
\end{align}
The observed order satisfies $T_{[1]}>\cdots>T_{[K]}$ almost surely, where $T_{[j]}$ corresponds to the candidate occurrence $C_{[j]}$. Conditional on $X$, the errors are i.i.d., independent of $(K,C_{1:K})$, and have an everywhere-positive density on $\R$.
\end{assumption}
The additive random-utility model is used in comparative-judgment theory \citep{thurstone2017law,yellott1977relationship}. We refer to $r_0(x,c)$ as the latent utility
of candidate $c$ given anchor $x$. The variables $T_j$ may be observed measurements or latent. The noise allows the observed order to differ from the ordering by $r_0$.

In addition to the reported candidates, we consider $B\geq1$ background candidates, denoted by $C_1^0,\ldots,C_B^0$. As in presence--background models \citep{ward2009presenceonly,fithian2013presenceonly}, background candidates need not be verified negatives. We write the complete observation as
\begin{align}
Z:=\bigl(X,K,C_{[1:K]},C_{1:B}^0\bigr). \label{eq:training-row}
\end{align}
In practice, the observed order and background candidates need not be available for every training row. We will consider estimation using separate samples carrying these two types of supervision.

\subsection{Contrastive and Ranking Objectives}
\label{subsec:learning-objectives}

Let $f:\cX\times\cC\to\R$ be a ranking function. To distinguish reported candidates from background candidates, we use the InfoNCE loss \citep{oord2018representation}, which compares each reported candidate with the $B$ background candidates. We refer to this loss as the contrastive loss and define the row loss and its population counterpart as
\begin{align}
\ell_{\CL}(f;Z) &:=-\frac{1}{K}\sum_{a=1}^{K} \log\frac{\exp\{f(X,C_{[a]})\}} {\exp\{f(X,C_{[a]})\} +\sum_{b=1}^{B}\exp\{f(X,C_b^0)\}},\ \ L_{\CL}(f) :=\E\ell_{\CL}(f;Z). \label{eq:standardcl-loss}
\end{align}

To learn the order among reported candidates, we consider a listwise ranking loss \citep{xia2008listwise} that compares the next candidate in the observed order with all remaining candidates at each stage. We define the row loss and its population counterpart as
\begin{align}
\ell_{\RCL}(f;Z) :=-\frac{1}{K-1}\sum_{t=1}^{K-1} \log\frac{\exp\{f(X,C_{[t]})\}} {\sum_{a=t}^{K}\exp\{f(X,C_{[a]})\}}, \ \  L_{\RCL}(f):=\E\ell_{\RCL}(f;Z). \label{eq:rankcl-loss}
\end{align}

The contrastive loss depends on which candidates are reported but not on their observed order, whereas the ranking loss depends on the observed order among reported candidates but does not require background candidates.  We use subscripts $\CL$ and $\RCL$ for the contrastive and ranking losses, respectively. Both losses are defined on a unit-temperature logit scale and are invariant to adding a function of the anchor alone to $f$. Such a shift does not change the ordering induced by $f$ for a given anchor. We minimize the population risks over measurable real-valued scores with finite risk. Whenever a minimizer has a finite conditional mean, we take its centered representative
\begin{align}
f(x,c)\leftarrow f(x,c)-\E\{f(X,C^+)\mid X=x\}. \label{eq:centered-representative-convention}
\end{align}
We write $f_{\CL}^\star$ and $f_{\RCL}^\star$ for the corresponding centered population minimizers.

\subsection{Ranking Criteria}
\label{subsec:decision-risks}

To evaluate how well $f$ recovers the observed order among reported candidates, we consider the C-index. We select two distinct reported occurrences uniformly and orient the pair at random, independently of their observed order. Let $(J,L)$ denote their indices before ranking. Under Assumption~\ref{ass:rankcl-random-utility}, the pair has a strict observed order almost surely.
Write
$$
\Delta f:=f(X,C_J)-f(X,C_L),
$$
and let $Y=1$ when $C_J$ precedes $C_L$ in the observed order and $Y=-1$ otherwise. The observed-order C-index is
$C(f):=\Pr(Y\Delta f>0)+\frac12\Pr(Y\Delta f=0)$.

To evaluate how well $f$ distinguishes reported candidates from background candidates, we consider the probability of ranking a reported candidate below a background candidate, with half weight given to ties. For a reported candidate $C^+$ and a background candidate $C^0=C_1^0$, write $\Delta_{+0}f:=f(X,C^+)-f(X,C^0)$ and define
\begin{align}
R_+(f):=\Pr(\Delta_{+0}f<0)+\frac12\Pr(\Delta_{+0}f=0). \label{eq:reported-background-ranking-risk}
\end{align}

We next examine whether the population minimizers of the two losses induce the same ordering and whether either minimizer is optimal with respect to both evaluation criteria.

\subsection{Population Targets}
\label{sec:population}

To characterize the population minimizer of the contrastive loss, we impose the following conditions on the reported-candidate and background laws.

\begin{assumption}[Reported--Background Sampling]
\label{ass:standardcl-iid-design}
Conditional on $(X,K)=(x,k)$, the background sample is independent of the reported row, with
\begin{align}
C_1^0,\ldots,C_B^0 \overset{\mathrm{i.i.d.}}{\sim}Q_x. \label{eq:standardcl-iid-design}
\end{align}
Assume that $P_x^+$ and $Q_x$ are mutually absolutely continuous and that $\log\dfrac{\dd{P_x^+}}{\dd{Q_x}}(C^+)$ is integrable conditional on $X=x$ for almost every $x$. Define the centered log density-ratio index by
\begin{align}
\lambda_0(x,c) &:=\log\dfrac{\dd{P_x^+}}{\dd{Q_x}}(c) -\E\left\{\left.\log\dfrac{\dd{P_X^+}}{\dd{Q_X}}(C^+)\right|X=x\right\}. \label{eq:centered-log-density-ratio-index}
\end{align}
\end{assumption}

The following lemma follows from the density-ratio characterization of the InfoNCE and ranking NCE objectives \citep{oord2018representation,macollins2018conditionalnce}.

\begin{lemma}[Population Target of the Contrastive Loss]
\label{lem:standardcl-population-score}
Suppose Assumption~\ref{ass:standardcl-iid-design} holds. Then the population minimizer $f_{\CL}$ satisfies
\begin{align*}
f_{\CL}(x,c) =\log\dfrac{\dd{P_x^+}}{\dd{Q_x}}(c)+b(x) \quad\text{for }Q_x\text{-almost every }c,
\end{align*}
for an anchor shift $b$. The centered representative satisfies $f_{\CL}^\star(x,c)=\lambda_0(x,c)$.
\end{lemma}

Thus, the population ordering induced by the contrastive loss is determined by the relative likelihood of a candidate being drawn from the reported rather than the background distribution. This ordering depends on both the reporting mechanism and the choice of background distribution, and need not reflect the latent utility $r_0$. \citet[Theorem~5 and Proposition~6]{xia2008listwise} established ranking consistency of the listwise likelihood loss under an order-preserving permutation law for a fixed candidate set. The following lemma characterizes the population score when the candidate sets are random under the random-utility model.
\begin{lemma}[Population Target of the Ranking Loss under Random Utility]
\label{lem:rankcl-random-row-rum-order}
Under Assumption~\ref{ass:rankcl-random-utility}, a strictly increasing $\psi_x$ on the conditional essential range of $r_0(x,C^+)$ satisfies
\begin{align}
f_{\RCL}^\star(x,C^+)=\psi_x\{r_0(x,C^+)\}\quad\text{a.s.\ conditional on }X=x. \label{eq:rankcl-rum-population-order}
\end{align}
The representative is centered under $P_x^+$.
\end{lemma}
The population minimizer of the ranking loss therefore preserves the latent utility order under the conditionally i.i.d.\ candidate-row design. In particular, recovery of the latent utility ordering does not require correct specification of the error distribution by the listwise likelihood loss.

\begin{remark}[Gumbel Ranking Errors]
\label{rem:rankcl-gumbel-pl}
If the errors in Assumption~\ref{ass:rankcl-random-utility} are independent standard Gumbel, the conditional ranking law is Plackett--Luce \citep{luce1959individual,plackett1975analysis,yellott1977relationship}. Conditional on the candidate occurrences $C_{1:K}$, the probability of their observed order (keeping occurrences distinct when candidate values coincide) is
\begin{align}
\prod_{t=1}^{K-1}\frac{\exp\{r_0(X,C_{[t]})\}}{\sum_{a=t}^{K}\exp\{r_0(X,C_{[a]})\}}. \label{eq:pl-ranking-model}
\end{align}
Under this law, $r_0(x,c)-r_0(x,c')$ is the pairwise log odds of ranking $c$ above $c'$, and an anchor-only shift leaves the law unchanged. The ranking loss in \eqref{eq:rankcl-loss} is the negative log-likelihood of the order of distinguishable candidate occurrences divided by $K-1$. Every population minimizer $f_{\RCL}$ satisfies $f_{\RCL}(X,C_j)-f_{\RCL}(X,C_\ell)=r_0(X,C_j)-r_0(X,C_\ell)$ almost surely for every co-occurring pair. Under the conditionally i.i.d.\ candidate sampling in Section~\ref{sec:model}, the centered representative satisfies $f_{\RCL}^\star=r_0$.
\end{remark}

Extensions of the population characterizations to dependent reported candidates under additional conditions are given in Appendix~\ref{app:population-proofs}.

\subsection{Population Ranking Gaps}\label{ranking-gap}

Lemmas~\ref{lem:standardcl-population-score}
and~\ref{lem:rankcl-random-row-rum-order}
establish that the contrastive and ranking losses
generally identify different population scores.
Whether these scores induce the same ordering
depends on the relationship between the
reported-to-background density ratio and the latent
utility. We now quantify the consequences of
disagreement between their orderings for both
evaluation criteria. For a ranking pair, write
$$
H_x(t):=\Pr(\varepsilon_L-\varepsilon_J\leq t\mid X=x),\qquad \ell_{\mathrm{ord}}(z):=\mathbf1\{z<0\}+\frac12\mathbf1\{z=0\}.
$$
The errors are conditionally i.i.d.\ with positive densities, so $H_x(0)=1/2$, $H_x(-t)=1-H_x(t)$, and $H_x$ is strictly increasing.

\begin{proposition}[Population C-index Gap under Random Utility]
\label{prop:rum-population-cindex}
Under Assumptions~\ref{ass:rankcl-random-utility} and \ref{ass:standardcl-iid-design}, the population C-index gap of $f_{\CL}^\star$ satisfies
\begin{align}
\Gamma_{\CL} :=\sup_g C(g)-C(f_{\CL}^\star) =\E\left[\left|2H_X(\Delta r_0)-1\right|\ell_{\mathrm{ord}}(\Delta\lambda_0 \Delta r_0)\right]. \label{eq:population-cindex-gap}
\end{align}
In particular, $\Gamma_{\CL}>0$ if $\Pr\{\Delta\lambda_0 \Delta r_0<0\}>0$.
\end{proposition}
$\Gamma_{\CL}$ weights disagreements between the two population orderings by the strength of the observed pairwise preference. Thus, the contrastive population score can remain suboptimal for observed-order ranking even when known exactly. The resulting C-index gap reflects a mismatch between the population target of the contrastive loss and the desired ranking, rather than estimation error. As we show in Subsection~\ref{subsec:single-task-theory}, a positive C-index gap persists as the contrastive sample size increases if strict reversals occur with positive probability.

Conversely, although the ranking population score is optimal for the observed-order C-index, it need not be optimal for reported–background discrimination. We characterize the excess $R_+$ risk in the following proposition. 
\begin{proposition}[Population Reported--Background Gap for the Ranking Loss]
\label{prop:rankcl-reported-background-gap}
Under Assumptions~\ref{ass:rankcl-random-utility} and \ref{ass:standardcl-iid-design}, the excess $R_+$ risk of the ranking population score satisfies
\begin{align}
\Gamma_{\RCL} :=R_+(f_{\RCL}^\star)-\inf_gR_+(g) =\E\left[\tanh\left(\frac{|\Delta_{+0}\lambda_0|}{2}\right)\ell_{\mathrm{ord}}(\Delta_{+0}r_0 \Delta_{+0}\lambda_0)\right]. \label{eq:rankcl-reported-background-gap}
\end{align}
In particular, $\Gamma_{\RCL}>0$ if $\Pr\{\Delta_{+0}r_0 \Delta_{+0}\lambda_0<0\}>0$.
\end{proposition}
The two propositions show that neither population score is necessarily optimal for both objectives. An important question for joint learning is whether disagreement between the two population orderings precludes the use of a common feature representation. The following example shows that, even when the scores share the same factor maps, a single ranking function need not attain both the optimal C-index and the minimum $R_+$ risk.

\begin{example}[Two-Candidate Conflict]
\label{lem:two-candidate-structural-conflict}
Under independent standard Gumbel ranking errors as in Remark~\ref{rem:rankcl-gumbel-pl}, fix one anchor, two candidate locations $a=1$ and $b=0$, row size $K=2$, and one background draw.  Let the two reported candidates be conditionally i.i.d.\ with $P^+(a)=p$, let $Q(a)=q$, assume $p,q\in(0,1)$, and let $r_0(a)-r_0(b)=\delta$, where
\begin{align}
(p-q)\delta<0. \label{eq:two-candidate-conflict-orientations}
\end{align}
Then every measurable scalar ranking function $g$ satisfies the following bound:
\begin{align}
&\max\left\{ \sup_h C(h)-C(g), R_+(g)-\inf_hR_+(h) \right\} \geq \frac12\min\left\{ 2p(1-p)\tanh(|\delta|/2),\ |p-q| \right\}>0. \label{eq:two-candidate-conflict-floor}
\end{align}
On $[0,1]$, the two orderings are restrictions of affine functions with opposite slopes, and both can be represented by a common two-dimensional candidate feature with separate linear heads.
\end{example}

Example~\ref{lem:two-candidate-structural-conflict}
illustrates that incompatibility of the population
orderings does not imply incompatibility of their
underlying feature representations. Although a
common scalar score cannot attain both population
optima, common features with task-specific scoring
functions can accommodate both orderings. This
observation motivates the joint learning procedure
developed in the next section, where we investigate
whether contrastive training data can improve
estimation of the features needed for ranking
without imposing the ordering induced by the
contrastive loss.

\section{Estimation Methods}
\label{sec:estimation}

We now study the estimation of the population scores characterized in Subsection~\ref{sec:population}. We consider two sampling designs. In the independent-sample design,
the ranking sample
$\mathcal D_{\RCL}=\{Z_{\RCL,i}\}_{i=1}^{n_{\RCL}}$
and the contrastive sample
$\mathcal D_{\CL}=\{Z_{\CL,i}\}_{i=1}^{n_{\CL}}$
are independent and consist of rows of the form
\begin{align}
Z_{\RCL,i}&:=(X_i,K_i,C_{i,[1:K_i]}),\qquad Z_{\CL,i}:=(X_i',K_i',C_{i,1:K_i'}',C_{i,1:B}^{0\prime}), \label{eq:two-training-samples}
\end{align}
respectively, where primes distinguish the contrastive sample from the ranking sample. Both samples share the anchor distribution and the reported-candidate law $P_x^+$. Only the ranking sample includes the observed order, while the contrastive sample includes the background draws. In the same-sample design, both types of supervision are observed
on the same $n$ i.i.d.\ rows $Z_1,\ldots,Z_n$ of the form
\eqref{eq:training-row}, where we set $n_{\RCL}=n_{\CL}=n$
and $Z_{\RCL,i}=Z_{\CL,i}=Z_i$ in the empirical losses.
In both designs, the row losses in
Subsection~\ref{subsec:learning-objectives} use only the
components needed for the corresponding loss.

\subsection{Single-Task Estimation}
\label{subsec:single-task-estimation}

We first estimate the two population scores $f_{\RCL}^\star$ and $f_{\CL}^\star=\lambda_0$ by minimizing their respective empirical losses.

\paragraph{Two-tower estimation.}
Let $d_x,d_c$ be positive integers, $\cX\subseteq[0,1]^{d_x}$, and $\cC\subseteq[0,1]^{d_c}$.  Fix a factorization dimension $r\geq1$, factor and head bounds $0<B_{\mathrm{fac}},B_A<\infty$, and smoothness radii $B_x,B_c>0$.
We represent anchors and candidates by $r$-dimensional vectors using two sparse networks with rectified linear unit (ReLU) activations from the classes $\mathcal G_{x,n,r}$ and $\mathcal G_{c,n,r}$, respectively, defined in Appendix~\ref{app:network-estimation}. We use bilinear scores clipped at a fixed level $M>0$ specified below. For $a>0$, let $\clip_a(z):=\max\{-a,\min(a,z)\}$. Define
\begin{align}
\mathcal F_{n,r}(a) :=\left\{ \clip_a\{u(x)^\top Av(c)\}: u\in\mathcal G_{x,n,r},\ v\in\mathcal G_{c,n,r},\ A\in[-B_A,B_A]^{r\times r} \right\}. \label{eq:standalone-ip-class}
\end{align}
The single-task estimators $\hat f_{\RCL}$ and $\hat f_{\CL}$ are exact unpenalized empirical risk minimizers (ERMs)
\begin{align}
\widehat f_{\RCL} &\in\argmin_{f\in\mathcal F_{n_{\RCL},r}(M)}\frac{1}{n_{\RCL}}\sum_{i=1}^{n_{\RCL}}\ell_{\RCL}(f;Z_{\RCL,i}),\qquad \widehat f_{\CL} \in\argmin_{f\in\mathcal F_{n_{\CL},r}(M)}\frac{1}{n_{\CL}}\sum_{i=1}^{n_{\CL}}\ell_{\CL}(f;Z_{\CL,i}). \label{eq:standardcl-standalone-erm}
\end{align}

We assume that the candidate contrasts of the two population scores admit smooth two-tower representations.

\begin{assumption}[Two-Tower Structure]
\label{ass:two-tower-structure}
Fix $s_x,s_c>0$. There exist factor maps $u_{\RCL,0},u_{\CL,0}:[0,1]^{d_x}\to[-B_{\mathrm{fac}},B_{\mathrm{fac}}]^r$ and $v_{\RCL,0},v_{\CL,0}:[0,1]^{d_c}\to[-B_{\mathrm{fac}},B_{\mathrm{fac}}]^r$ and matrices $W_{\RCL,0},W_{\CL,0}\in[-B_A,B_A]^{r\times r}$ such that, for almost every anchor and candidate pairs on the common support,
\begin{align}
f_{\RCL}^\star(x,c)-f_{\RCL}^\star(x,c')&=u_{\RCL,0}(x)^\top W_{\RCL,0}\{v_{\RCL,0}(c)-v_{\RCL,0}(c')\},\notag\\
f_{\CL}^\star(x,c)-f_{\CL}^\star(x,c')&=u_{\CL,0}(x)^\top W_{\CL,0}\{v_{\CL,0}(c)-v_{\CL,0}(c')\}. \label{eq:standardcl-index-factorization}
\end{align}
The coordinates of $u_{\RCL,0}$ and $u_{\CL,0}$ belong to $\mathcal H^{s_x}(d_x,B_x)$, and those of $v_{\RCL,0}$ and $v_{\CL,0}$ belong to $\mathcal H^{s_c}(d_c,B_c)$, where the H\"older--Sobolev class $\mathcal H^s(d,B)$ on $[0,1]^d$ with smoothness $s$ and radius $B$ is defined in Appendix~\ref{app:network-estimation}.
The logit bound satisfies $M\geq 2r^2B_{\mathrm{fac}}^2B_A$.
\end{assumption}
The two score factorizations may not share the same factor maps. The parameters $s_x$ and $s_c$ specify the smoothness of the anchor and candidate factors, respectively. Under standard Gumbel errors, $f_{\RCL}^\star=r_0$, so the ranking part of Assumption~\ref{ass:two-tower-structure} holds whenever the centered utility has the representation $r_0(x,c)=u_{\RCL,0}(x)^\top W_{\RCL,0}v_{\RCL,0}(c)$.

\subsection{Joint Estimation with Shared Representations}
\label{sec:scalar-compatibility}
\label{subsec:joint-shared-representations}

As we saw in Example~\ref{lem:two-candidate-structural-conflict}, a single ranking function may not simultaneously attain the optimal C-index and the minimum $R_+$ risk even when the two population scores share the same factor maps. Motivated by multitask representation learning \citep{maurer2016multitask,collins2024multitask}, we introduce SHared representations for contrastive And Ranking Estimation (\jointcl{}) with shared anchor and candidate factors and task-specific linear heads for the two losses. 

\begin{assumption}[Shared Two-Tower Structure]
\label{ass:shared-two-tower-structure}
The factorizations in Assumption~\ref{ass:two-tower-structure} can be chosen so that
\begin{align*}
    u_{\RCL,0}(x)&=u_{\CL,0}(x)=:u_0(x),\qquad v_{\RCL,0}(c) =v_{\CL,0}(c)=:v_0(c)
\end{align*}
for almost every anchor and candidate on the common support.
\end{assumption}
Under this assumption, the two population scores depend on the same features, while the matrices $W_{\RCL,0}$ and $W_{\CL,0}$ may differ.

To estimate the two population scores under the shared structure, we learn common factor maps $u$ and $v$ and introduce task-specific linear transformations of their outputs. For $R>0$, let $\mathcal B_F(R):=\{A\in\mathbb R^{r\times r}:\|A\|_F\leq R\}$ be a Frobenius ball of radius $R$. Fix head radii $R_{A,\RCL},R_{A,\CL}>0$ with $R_{A,\RCL}^2,R_{A,\CL}^2\geq r^{3/2}B_A$ and take $(A_{x,\RCL},A_{c,\RCL})\in\mathcal B_F(R_{A,\RCL})^2$ and $(A_{x,\CL},A_{c,\CL})\in\mathcal B_F(R_{A,\CL})^2$. The task-specific scores are
\begin{align*}
f_{\RCL}(x,c)&=\left\langle A_{x,\RCL}u(x),A_{c,\RCL}v(c)\right\rangle,\ \  f_{\CL}(x,c) =\left\langle A_{x,\CL}u(x),A_{c,\CL}v(c)\right\rangle.
\end{align*}
Both scores are bilinear in the shared factors. The chosen radii allow the matrices $W_{\RCL,0}$ and $W_{\CL,0}$ to be represented by the corresponding linear heads (see Lemma~\ref{lem:joint-factorized-head-image} in the Appendix). The two heads can produce different within-anchor orderings using the same factor maps.

For $\alpha\in[0,1]$, define the population objective
\begin{align}
L_{J,\alpha}(f_{\RCL},f_{\CL}) :=\alpha L_{\RCL}(f_{\RCL})+(1-\alpha)L_{\CL}(f_{\CL}). \label{eq:two-head-joint-objective}
\end{align}
At $\alpha=1$ and $\alpha=0$, the objective reduces to $L_{\RCL}$ and $L_{\CL}$, respectively. Under the shared structure, bilinear scores with the common population factors can minimize the two population losses simultaneously. Hence, for $0<\alpha<1$, the centered scores of any population minimizer of $L_{J,\alpha}$ coincide with $f_{\RCL}^\star$ and $f_{\CL}^\star=\lambda_0$, respectively. 

We use the same bounded tower outputs as in single-task estimation
but do not clip the bilinear scores. Bounded tower outputs and head
matrices keep the scores uniformly bounded.  Define
\begin{align}
    \mathcal F_{J,n,r} =\Big\{(f_{\RCL},f_{\CL}): & f_{\RCL}(x,c)=\langle A_{x,\RCL}u(x),A_{c,\RCL}v(c)\rangle,\quad f_{\CL}(x,c)=\langle A_{x,\CL}u(x),A_{c,\CL}v(c)\rangle,\notag\\
    &u\in\mathcal G_{x,n,r}, \ v\in\mathcal G_{c,n,r},\ (A_{x,\RCL},A_{c,\RCL})\in\mathcal B_F(R_{A,\RCL})^2,\ (A_{x,\CL},A_{c,\CL})\in\mathcal B_F(R_{A,\CL})^2 \Big\}.
\label{eq:joint-ip-class}
\end{align}

For both sampling designs, we minimize the empirical counterpart
of \eqref{eq:two-head-joint-objective},
\begin{align*}
&\frac{\alpha}{n_{\RCL}}\sum_{i=1}^{n_{\RCL}}
\ell_{\RCL}(f_{\RCL};Z_{\RCL,i})+\frac{1-\alpha}{n_{\CL}}\sum_{i=1}^{n_{\CL}}
\ell_{\CL}(f_{\CL};Z_{\CL,i}).
\end{align*}
The two designs differ in the choice of network resolutions and
loss weights considered in the theoretical analysis.
For the same-sample design, let
\begin{align}
(&\widehat u,\widehat v, \widehat A_{x,\RCL},\widehat A_{c,\RCL},
\widehat A_{x,\CL},\widehat A_{c,\CL})\notag\\
&\quad\in\argmin_{\substack{ u\in\mathcal G_{x,n,r}, v\in\mathcal
G_{c,n,r}\\
(A_{x,\RCL},A_{c,\RCL})\in\mathcal B_F(R_{A,\RCL})^2,
(A_{x,\CL},A_{c,\CL})\in\mathcal B_F(R_{A,\CL})^2}}
\frac{1}{n}\sum_{i=1}^n\left\{
\alpha\ell_{\RCL}(f_{\RCL};Z_i)+(1-\alpha)\ell_{\CL}(f_{\CL};Z_i)
\right\}. \label{eq:joint-two-head-erm}
\end{align}
Write $(\widehat f_{\RCL}^{\mathrm{Joint}},\widehat
f_{\CL}^{\mathrm{Joint}})$ for the resulting scores.
For the independent-sample design, we index the tower resolutions by $n_{\CL}+n_{\RCL}$ and weight the two empirical losses by their sample sizes, as in the sample-centric weighting of \citet{zakerinia2025fast}. With $\alpha=n_{\RCL}/(n_{\RCL}+n_{\CL})$,
the \jointcl{} estimator solves
\begin{align}
  (&\widehat u^J,\widehat v^J, \widehat A_{x,\RCL}^J,\widehat A_{c,\RCL}^J, \widehat A_{x,\CL}^J,\widehat A_{c,\CL}^J)\nonumber\\
  &\quad\in \argmin_{\substack{ u\in\mathcal G_{x,n_{\CL}+n_{\RCL},r}, v\in\mathcal G_{c,n_{\CL}+n_{\RCL},r}\\
  (A_{x,\RCL},A_{c,\RCL})\in\mathcal B_F(R_{A,\RCL})^2,\\(A_{x,\CL},A_{c,\CL})\in\mathcal B_F(R_{A,\CL})^2}} \frac{1}{n_{\RCL}+n_{\CL}}\left\{ \sum_{i=1}^{n_{\RCL}}\ell_{\RCL}(f_{\RCL};Z_{\RCL,i}) +\sum_{i=1}^{n_{\CL}}\ell_{\CL}(f_{\CL};Z_{\CL,i}) \right\}. \label{eq:joint-unequal-erm}
\end{align}
Denote the resulting scores by $(\widehat f_{\RCL}^J,\widehat f_{\CL}^J)$. The weight of the ranking loss in estimating the shared factors becomes smaller when ranking supervision is scarce.

\section{Theoretical Properties}
\label{sec:theory}

We study the convergence rates of the single-task
and joint estimators under the two sampling designs
and establish minimax optimality for ranking-only and joint estimation.
For nonnegative quantities $a,b$, write
$a\lesssim b$ if $a\leq Cb$ for a constant $C>0$,
$a\gtrsim b$ if $b\lesssim a$, and $a\asymp b$
if both inequalities hold. Constants denoted by
$c,C$ and the implicit constants in these
comparisons may change from line to line but
depend only on the fixed structural, smoothness,
boundedness, and row-size constants of the
relevant result, not on the sample size,
network resolutions, or confidence level.
\subsection{Convergence Rates for Single-Task Estimators}
\label{subsec:single-task-theory}

To relate the estimation error of the ranking score to the
C-index gap, we assume that $|2H_X(\Delta r_0)-1|$ is
bounded above by a constant multiple of
$|\Delta f_{\RCL}^\star|$. This condition holds under the PL
model with bounded utility scores. We also require i.i.d.\ training rows, bounded row sizes, and
a fixed number of independently sampled background candidates
for the contrastive loss. The sampling and pairwise preference regularity conditions
are given in Appendix~\ref{app:network-estimation}.

The following theorem compares the C-index gaps of the two
estimators. The rates depend on the smoothness and dimensions of the
anchor and candidate factors through
\begin{align}
\chi &:=
\min\left\{\frac{2s_x}{2s_x+d_x},\frac{2s_c}{2s_c+d_c}\right\}.
\label{eq:single-task-smoothness-index}
\end{align}
\begin{theorem}[Observed-Order C-index]
\label{thm:finite-sample-observed-cindex}
Suppose Assumption~\ref{ass:rankcl-random-utility}, the sampling conditions
in Assumption~\ref{ass:standalone-sampling}, the conditions for
$f_{\RCL}^\star$ and the logit bound in Assumption~\ref{ass:two-tower-structure},
and the upper regularity bound in Assumption~\ref{ass:rankcl-pair-calibration} hold. For fixed $r$ and all
sufficiently large $n_{\RCL}$, the network architectures can be
chosen so that, with probability at least $1-\exp\{-\Omega(\log^2
n_{\RCL})\}$, the ranking-only C-index gap satisfies
\begin{align}
0\leq \sup_f C(f)-C(\widehat f_{\RCL}) \lesssim
\left(\frac{n_{\RCL}}{\log^4 n_{\RCL}}\right)^{-\chi/2}.
\label{eq:rankcl-observed-cindex-finite}
\end{align}
For $\widehat f_{\CL}$, if Assumption~\ref{ass:standardcl-iid-design}
and the conditions for $f_{\CL}^\star$ in
Assumption~\ref{ass:two-tower-structure} also hold, then for all
sufficiently large $n_{\CL}$, with probability at least
$1-\exp\{-\Omega(\log^2 n_{\CL})\}$,
\begin{align}
&\left|\sup_f C(f)-C(\widehat f_{\CL})-\Gamma_{\CL}\right| \lesssim
\inf_{t>0}\left[ \Pr\{|\Delta\lambda_0|\leq t\}
+t^{-2}\left(\frac{n_{\CL}}{\log^4 n_{\CL}}\right)^{-\chi} \right],
\label{eq:standardcl-observed-cindex-finite}
\end{align}
where $\Gamma_{\CL} \geq (\underline b/(2M))
\E\left[-\Delta\lambda_0\Delta f_{\RCL}^\star
\mathbf1\{\Delta\lambda_0\Delta f_{\RCL}^\star<0\}\right]$ holds
under the two-sided regularity condition in
Assumption~\ref{ass:rankcl-pair-calibration} and
$\|\lambda_0\|_\infty\leq M$.
\end{theorem}

Theorem~\ref{thm:finite-sample-observed-cindex} shows that $\widehat
f_{\RCL}$ is consistent for the observed-order C-index, with a
convergence rate governed by the smoothness and dimensions of the
anchor and candidate factors. On the other hand, if
$\Pr(\Delta\lambda_0=0)=0$, the right-hand side of
\eqref{eq:standardcl-observed-cindex-finite} converges to zero, and
hence the C-index gap of $\widehat f_{\CL}$ converges in probability
to $\Gamma_{\CL}$ as $n_{\CL}\to\infty$. In particular, if
$\Pr\{\Delta\lambda_0\Delta f_{\RCL}^\star<0\}>0$, this limiting gap
is strictly positive.

For reported--background discrimination, however, the contrastive
population score $f_{\CL}^\star$ minimizes $R_+$. Under the
single-task estimation conditions,
Corollary~\ref{thm:standardcl-discrimination-topk} in
Appendix~\ref{app:decision-transfer} establishes $R_+(\widehat
f_{\CL})-\inf_gR_+(g)\to0$. Thus, $\widehat f_{\CL}$ can be
consistent for bipartite ranking while remaining suboptimal for
within-row ranking.

The squared pairwise score error bounds for both estimators, from
which we derive these C-index bounds using the upper regularity
bound for $\widehat f_{\RCL}$, are given in
Theorem~\ref{thm:standalone-score-bounds} in the Appendix.

\subsection{Joint Estimation on the Same Rows}
\label{subsec:same-sample-theory}

We first consider the same-sample design with
$\alpha\in[\underline\alpha,1-\underline\alpha]$ for a fixed
$\underline\alpha\in(0,1/2)$.
Under the shared two-tower structure and the conditions of
Theorem~\ref{thm:joint-score-bound} in
Appendix~\ref{app:joint-proofs}, the network resolutions
can be chosen so that, with probability at least $1-\delta$,
\begin{align*}
    \E\left[\{\Delta\widehat f_{\RCL}^{\mathrm{Joint}} -\Delta f_{\RCL}^\star\}^2\right] +\E\left[\{\Delta_{+0}\widehat f_{\CL}^{\mathrm{Joint}} -\Delta_{+0}f_{\CL}^\star\}^2\right] &\lesssim \left(\frac{n}{\log^4 n}\right)^{-\chi} +\frac{\log(2/\delta)}{n}.
\end{align*}
Under the upper regularity bound in
Assumption~\ref{ass:rankcl-pair-calibration},
Corollary~\ref{thm:joint-simultaneous-decisions} gives,
on the same event,
\begin{align*}
    \max\big\{\sup_f C(f)-C(\widehat f_{\RCL}^{\mathrm{Joint}}), \quad R_+(\widehat f_{\CL}^{\mathrm{Joint}})-\inf_gR_+(g)\big\} &\lesssim\left\{ \left(\frac{n}{\log^4 n}\right)^{-\chi} +\frac{\log(2/\delta)}{n}\right\}^{1/2}.
\end{align*}
Thus, joint estimation attains the same orders of convergence
as the single-task estimators for both criteria, even when
the two population orderings disagree.

\subsection{Joint Estimation with Unequal Sample Sizes}
\label{subsec:scarce-ranking-transfer}

We next investigate whether incorporating contrastive training data
through the shared factors improves the C-index of the ranking
estimator. We are particularly interested in the setting where
$n_{\RCL}$ is small relative to $n_{\CL}$, as in transfer learning
with limited target-task observations
\citep{tripuraneni2020transfer,du2021fewshot}.

We assume that the contrastive population score identifies
the shared feature directions. Let $\nu_x$ and $\nu_c$ be
reference probability measures on the anchor and candidate
domains, with $X\sim\nu_x$ in both samples. For fixed positive
constants $\gamma_x,\gamma_c,\gamma_{\CL}$, suppose
\begin{align*}
    \lambda_{\min}\{\E_{\nu_x}[u_0(X)u_0(X)^\top]\} \geq\gamma_x,\quad \lambda_{\min}\{\operatorname{Cov}_{\nu_c}(v_0(C))\} \geq\gamma_c,\quad \sigma_r(W_{\CL,0}) \geq\gamma_{\CL}.
\end{align*}
Set $\kappa_{\CL}:=\sqrt{\gamma_x}\gamma_{\CL}\sqrt{\gamma_c}$.
The first two conditions ensure that all $r$ factor directions
are present under the reference laws, and the last ensures
that the contrastive score uses all of these directions.
We also require the density of $P_x^+$ relative to $\nu_c$ to be
bounded above and away from zero. The sampling and nondegeneracy
conditions are given in Assumption~\ref{ass:sparse-ranking-transfer}.
We also require $n_{\RCL}$ to grow sufficiently fast relative
to $n_{\CL}$, as specified in
Assumption~\ref{ass:joint-sparse-ranking-sample-size}.
Both assumptions are given in Appendix~\ref{app:joint-proofs}.

\begin{theorem}[Sample-Weighted \jointcl{}]
\label{thm:joint-sparse-ranking}
Suppose Assumptions~\ref{ass:rankcl-random-utility},
\ref{ass:standardcl-iid-design}, \ref{ass:two-tower-structure},
\ref{ass:shared-two-tower-structure}, the sampling and nondegeneracy
conditions in Assumption~\ref{ass:sparse-ranking-transfer}, and the
upper regularity bound in Assumption~\ref{ass:rankcl-pair-calibration} hold. Let the
contrastive and ranking samples be independent, with i.i.d.\ rows
within each sample, and suppose the ranking-head radius $R_{A,\RCL}$ is sufficiently large relative to
the structural constants. For fixed $r$ and all sufficiently large
$n_{\CL},n_{\RCL}$ satisfying the relative sample-size condition in
Assumption~\ref{ass:joint-sparse-ranking-sample-size}, the estimator
\eqref{eq:joint-unequal-erm} satisfies, with probability at least
$1-\exp\{-\Omega(\log^2(n_{\CL}+n_{\RCL}))\}$,
\begin{align}
    0\leq \sup_g C(g)-C(\widehat f_{\RCL}^J) &\lesssim \left\{\kappa_{\CL}^{-2}\left(\frac{n_{\CL}+n_{\RCL}}{\log^4(n_{\CL}+n_{\RCL})}\right)^{-\chi}+\frac{\log^2(n_{\CL}+n_{\RCL})}{n_{\RCL}}\right\}^{1/2}. \label{eq:joint-sparse-ranking-cindex}
\end{align}
\end{theorem}
To understand the benefit of incorporating contrastive training data,
we compare the C-index bound in
Theorem~\ref{thm:joint-sparse-ranking} with that for ranking-only
estimation in Theorem~\ref{thm:finite-sample-observed-cindex}. Up to
logarithmic factors, the two bounds are
\begin{align*}
\text{Ranking-only:}\quad \sup_g C(g)-C(\widehat f_{\RCL})&\lesssim
n_{\RCL}^{-\chi/2},\\
\text{\jointcl{}:}\quad \sup_g C(g)-C(\widehat f_{\RCL}^J)&\lesssim
\kappa_{\CL}^{-1}(n_{\CL}+n_{\RCL})^{-\chi/2}+n_{\RCL}^{-1/2}.
\end{align*}
The nonparametric term in the bound for \jointcl{} depends on the
combined sample size $n_{\CL}+n_{\RCL}$ rather than $n_{\RCL}$, while
the term associated with estimation of the ranking-specific head
depends on $n_{\RCL}$ alone. The factor $\kappa_{\CL}^{-1}$ in the
former term reflects the strength of identification of the shared
factors by the contrastive population score.

Ignoring logarithmic factors, under the relative sample-size condition in
Assumption~\ref{ass:joint-sparse-ranking-sample-size} and for fixed
$\kappa_{\CL}>0$, the bound for \jointcl{} is of smaller order than
that for ranking-only estimation when $n_{\RCL}/n_{\CL}\to0$. When
$n_{\RCL}$ is of order $n_{\CL}$ or larger, the two bounds are of the
same order up to logarithmic factors.

A squared ranking-score error bound analogous to
\eqref{eq:rankcl-standalone-score-bound} is given in
Appendix~\ref{app:joint-proofs}, and the rate-optimal tower
resolutions are given in Appendix~\ref{app:network-estimation}.

For reported--background discrimination, under the conditions of
Theorem~\ref{thm:joint-sparse-ranking} and when $n_{\RCL}\leq n_{\CL}$,
Corollary~\ref{cor:joint-sparse-ranking-positive-risk} in
Appendix~\ref{app:joint-proofs} gives, with probability at least
$1-\exp\{-\Omega(\log^2(n_{\CL}+n_{\RCL}))\}$,
\begin{align*}
0\leq R_+(\widehat f_{\CL}^J)-\inf_gR_+(g)
\lesssim\left(\frac{n_{\CL}}{\log^4 n_{\CL}}\right)^{-\chi/2}.
\end{align*}
This matches the rate for contrastive-only estimation.

\subsection{Minimax Optimality}
\label{sec:minimax}
\label{subsec:joint-minimax}

The minimax lower bounds for ranking-only estimation are given
in Theorems~\ref{thm:standalone-rank-minimax} and
\ref{thm:rankcl-cindex-minimax} in Appendix~\ref{app:minimax-proofs}.
For the same-sample design, Theorem~\ref{thm:joint-minimax-rate}
in Appendix~\ref{app:minimax-proofs} establishes a lower bound
of order $n^{-\chi}$ for the sum of the two squared pairwise
score errors. This matches the upper bound in
Theorem~\ref{thm:joint-score-bound} up to logarithmic factors
in expected risk. Thus, the same-sample estimator is minimax
optimal for joint score estimation up to logarithmic factors.

For independent samples, we study minimax optimality with respect
to the C-index of the ranking estimator. Let
$\mathcal P_{\mathrm{tr}}(s_x,s_c,r)$ be the class of two-sample
laws satisfying the shared two-tower structure, with fixed
smoothness, pairwise preference regularity, and structural and sampling bounds,
as defined in \eqref{eq:sparse-minimax-model-class} in
Appendix~\ref{app:minimax-proofs}.

For $P\in\mathcal P_{\mathrm{tr}}(s_x,s_c,r)$, write $C_P(f)$ for the
observed-order C-index under $P$. The lower bound below requires the
model class to contain sufficiently rich families of shared factors
and ranking-specific heads.

\begin{theorem}[Minimax Lower Bound for the C-index]
\label{thm:sparse-ranking-minimax}
Suppose the fixed structural constants satisfy the richness conditions
for the shared factors and ranking-specific heads in
Lemma~\ref{lem:sparse-ranking-constructive-family}.
For fixed $r$ and all sufficiently large $n_{\RCL},n_{\CL}$,
\begin{align}
\inf_{\widetilde f_{\RCL}}\sup_{P\in\mathcal
P_{\mathrm{tr}}(s_x,s_c,r)} \E_P[\sup_g C_P(g)-C_P(\widetilde
f_{\RCL})]&\gtrsim
\left\{(n_{\CL}+n_{\RCL})^{-\chi}+n_{\RCL}^{-1}\right\}^{1/2}.
\label{eq:sparse-ranking-cindex-minimax-lower}
\end{align}
The infimum ranges over estimators based on both samples.
\end{theorem}

The two terms in the lower bound correspond to estimating the shared
factors and the ranking-specific head, respectively, as in the upper
bound for \jointcl{}. Under the conditions of
Theorem~\ref{thm:sparse-ranking-minimax} and the relative sample-size
condition in Assumption~\ref{ass:joint-sparse-ranking-sample-size}, the C-index
upper bound \eqref{eq:joint-sparse-ranking-cindex} matches the lower
bound up to logarithmic factors in expected risk, provided the
ranking-head radius is sufficiently large uniformly over $\mathcal
P_{\mathrm{tr}}(s_x,s_c,r)$. Thus, \jointcl{} attains the minimax
rate up to logarithmic factors over this model class.

\section{Simulation Studies and Real Data Applications}
\label{sec:experiments}
We conduct simulation studies to examine the consequences of disagreement between the two population orderings, the effect of misspecification of the shared factor structure, and the benefits of incorporating contrastive supervision when ranking supervision is limited. We then use the NHGRI--EBI GWAS Catalog to examine ranking accuracy and discrimination of reported SNPs from sampled backgrounds, and evaluate the trained models on associations from the Million Veteran Program (MVP).

\subsection{Simulation Studies}
\label{subsec:experiment-synthetic}

\paragraph{Recovery of the ranking order.}
We first examine the recovery of the true ranking
score $r_0$ and its induced ordering with and
without ranking supervision. We generate rankings from the PL model over 64 candidates, varying the row size from three to ten, and evaluate both ranking
accuracy and the correlation between the estimated
scores and $r_0$. As shown in Table \ref{tab:experiment-variable-k}, the C-index of the contrastive estimator (labeled CL in figures and tables) is close to .5, and its estimated scores have little correlation with the latent utilities. In contrast, the ranking-only estimator substantially improves both measures. These results illustrate that the reported candidates alone may contain little information about their relative order.

\begin{table}[!ht]
\centering
\caption{Ranking performance under the PL model with varying row sizes. Performance is measured by the C-index and the Pearson correlation between the estimated scores and latent utilities $r_0$. Entries are means (standard deviations) across replications, with the largest mean in each column in boldface.}
\label{tab:experiment-variable-k}
\begin{tabular}{lcc}
\toprule
Method & C-index & Correlation with $r_0$ \\
\midrule
CL & $.51\ (.044)$ & $.0022\ (.16)$ \\
Ranking-only & $\mathbf{.67}\ (.037)$ & $\mathbf{.82}\ (.051)$ \\
\bottomrule
\end{tabular}
\end{table}

\paragraph{Population C-index gap.}
To examine how disagreement between the two population orderings affects the C-index gap $\Gamma_{\CL}$ in \eqref{eq:population-cindex-gap}, we use a construction on the sphere in which the directions corresponding to the PL utility and reported density have correlation $\rho$ for each anchor. The quantities in Table~\ref{tab:experiment-spherical-gap} are computed directly on finite grids.  As $\rho$ decreases from $1$ to $-.5$, the two target orderings increasingly disagree, and the population C-index gap increases substantially.  The lower bound in Theorem~\ref{thm:finite-sample-observed-cindex} remains nonnegative and no larger than the exact gap in every replicate. These results illustrate the loss in ranking accuracy that can persist even when the contrastive population score is known.

\begin{table}[!ht]
\centering
\caption{Loss in ranking accuracy due to disagreement between the contrastive and ranking population scores, with their alignment controlled by $\rho$. We report the C-index attained by the contrastive population score $f_{\CL}^\star$,
the amount by which it falls below the optimal C-index (C-index gap), and the theoretical lower bound for this gap in
Theorem~\ref{thm:finite-sample-observed-cindex}.
Entries are means (standard deviations)
over ten replications.}
\label{tab:experiment-spherical-gap}
\begin{tabular}{cccc}
\toprule
Score alignment ($\rho$) & C-index gap &
Lower bound & C-index of $f_{\CL}^\star$ \\ \midrule
$1$   & $.00\ (.00)$ & $.00\ (.00)$ & $.64\ (.0009)$ \\
$.5$  & $.079\ (.0030)$ & $.0087\ (.0004)$ & $.57\ (.0038)$ \\
$0$   & $.15\ (.0029)$ & $.024\ (.0008)$ & $.50\ (.0033)$ \\
$-.5$ & $.21\ (.0029)$ & $.045\ (.0014)$ & $.43\ (.0018)$ \\
\bottomrule
\end{tabular}
\end{table}

\paragraph{Effect of the shared factor structure.}
We next examine whether shared factors can represent conflicting population orderings and how joint estimation is affected by misspecification of the shared factor structure. We construct two rank-three population score matrices with independent Gaussian perturbations and vary the similarity between their task-specific matrices and the overlap between their row and column subspaces. Let $\rho$ denote the cosine similarity between the two task-specific matrices with respect to the Frobenius inner product. We measure subspace overlap by the common cosine of the principal angles, which ranges from zero for orthogonal subspaces to one for identical subspaces.  The common-scalar estimator applies rank-three truncated singular value decomposition (SVD) to the average of the two noisy matrices.  The two-head estimator projects both onto a common estimated row/column subspace with task-specific scores, whereas the independent estimator applies rank-three SVD to each task separately.  For each task, we compute the proportion of correctly ordered candidate pairs with unequal noiseless scores within each row, with half credit for predicted ties, and average over rows. Table~\ref{tab:experiment-shared-subspace} reports the smaller of the two accuracies.  

When the factor spaces coincide, the two-head estimator maintains ordering accuracy above $.99$ even when the task orders conflict, whereas the common-scalar accuracy falls to .57 at $\rho=-.8$. Under disjoint subspaces, the shared factorization is misspecified. The negative-transfer gap is the two-head estimator's average ordering error across the two tasks minus that of the independent estimator. At $\rho=0$, two-head accuracy decreases to $.81$, compared with $.99$ for the independent estimator, and its mean negative-transfer gap is $.14$. Thus, disagreement between the population orderings need not be detrimental to joint estimation with separate heads, whereas misspecification of the shared factor structure can lead to negative transfer.

\begin{table}[!ht]
\centering
\caption{Ordering accuracy for joint and separate
estimation under varying degrees of factor-space
overlap and similarity between task-specific
matrices. Factor-space overlap is 1 for identical
subspaces and 0 for orthogonal subspaces, and
$\rho$ denotes the cosine similarity between
the task-specific matrices. For each method,
we report the smaller of the two task-specific
pairwise ordering accuracies.
Entries are means (standard deviations) over
ten replications, with the largest mean in
each row in boldface.}
\label{tab:experiment-shared-subspace}
\begin{tabular}{ccccc}
\toprule
\shortstack{Factor-space\\overlap} &
\shortstack{Matrix similarity\\($\rho$)} &
\shortstack{Common\\score} &
\shortstack{Shared factors,\\separate scores} &
\shortstack{Separate\\estimation} \\
\midrule
$1$ & $-.8$ & $.5696\ (.0244)$ & $\mathbf{.9931}\ (.0003)$ & $.9892\ (.0019)$ \\
$1$ & $0$   & $.7288\ (.0146)$ & $\mathbf{.9931}\ (.0005)$ & $.9886\ (.0014)$ \\
$1$ & $.8$  & $.8975\ (.0191)$ & $\mathbf{.9935}\ (.0004)$ & $.9900\ (.0012)$ \\
$0$ & $0$   & $.6758\ (.0286)$ & $.8066\ (.0477)$ & $\mathbf{.9876}\ (.0034)$ \\
\bottomrule
\end{tabular}
\end{table}

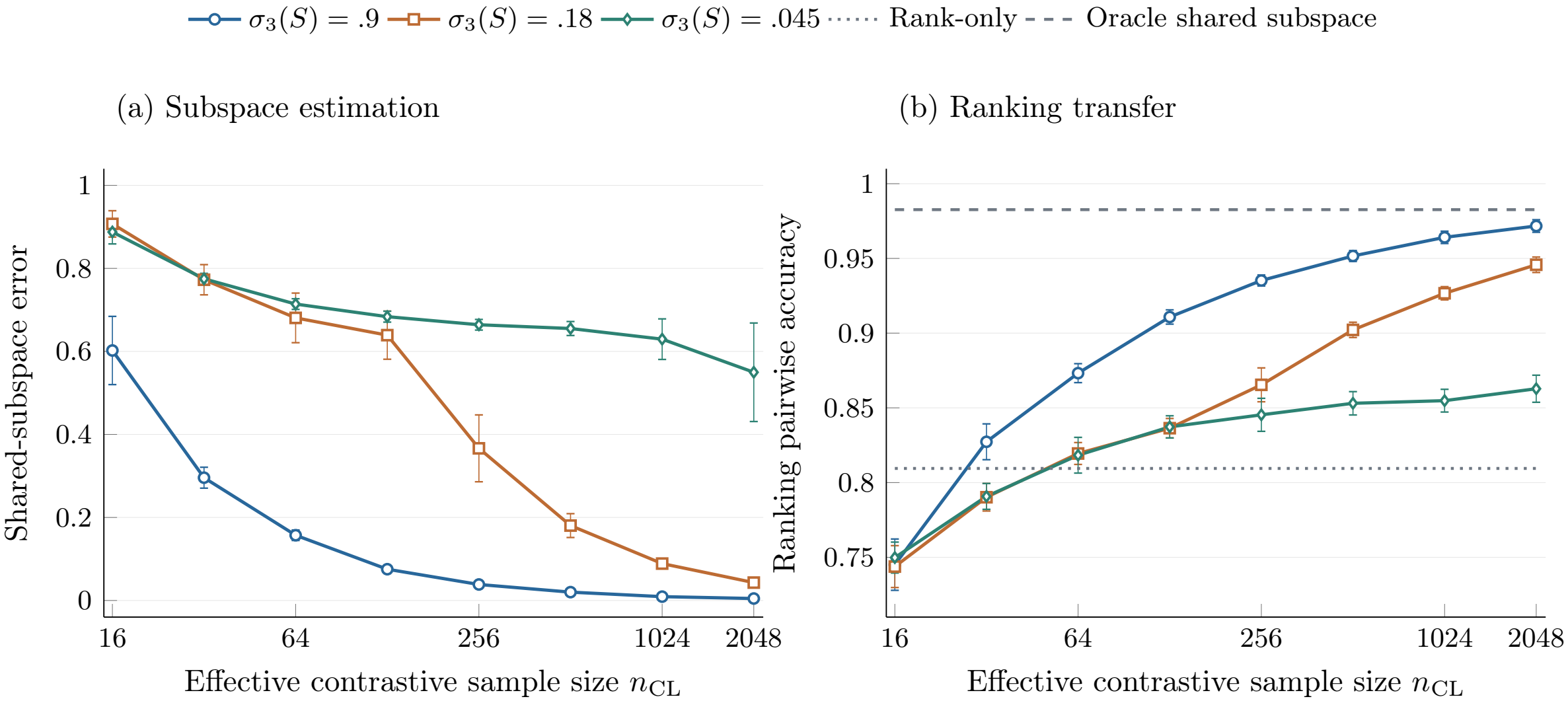
\begin{figure}[!ht]
\centering
\resizebox{\textwidth}{!}{
\definecolor{rankblue}{HTML}{28679B}
\definecolor{rankamber}{HTML}{BD6B33}
\definecolor{rankteal}{HTML}{2D8273}
\definecolor{rankgray}{HTML}{6F7883}
\begin{tikzpicture}
\begin{groupplot}[
group style={group size=2 by 1,horizontal sep=1.4cm},
width=7.5cm,height=5.1cm,scale only axis,
xmode=log,log basis x=2,xmin=15,xmax=2200,
xtick={16,64,256,1024,2048},xticklabels={16,64,256,1024,2048},
xlabel={Effective contrastive sample size $n_{\CL}$},
grid=major,ymajorgrids,xmajorgrids=false,
grid style={draw=black!10,line width=.2pt},
tick style={black!55},tick label style={font=\footnotesize},
label style={font=\small},
title style={font=\small,at={(0,1.03)},anchor=south west},
axis x line*=bottom,axis y line*=left,
axis line style={line width=.4pt},
error bars/y dir=both,error bars/y explicit,
error bars/error mark options={rotate=90,mark size=1.3pt,line width=.5pt},
legend style={draw=none,fill=none,font=\footnotesize},
legend columns=5,
]
\nextgroupplot[title={(a) Subspace estimation},ylabel={Shared-subspace error},ymin=-.04,ymax=1.04,ytick={0,.2,.4,.6,.8,1}]
\addplot+[color=rankblue,mark=*,mark size=1.65pt,mark options={fill=white,line width=.8pt},line width=1.05pt,error bars/error bar style={line width=.35pt}] coordinates {
(16,0.602227) +- (0,0.082174)
(32,0.295782) +- (0,0.025206)
(64,0.157168) +- (0,0.012693)
(128,0.075324) +- (0,0.006162)
(256,0.038524) +- (0,0.002039)
(512,0.020079) +- (0,0.001750)
(1024,0.009230) +- (0,0.000545)
(2048,0.004708) +- (0,0.000337)
};
\addplot+[color=rankamber,mark=square*,mark size=1.65pt,mark options={fill=white,line width=.8pt},line width=1.05pt,error bars/error bar style={line width=.35pt}] coordinates {
(16,0.907195) +- (0,0.031719)
(32,0.772680) +- (0,0.036385)
(64,0.680757) +- (0,0.059769)
(128,0.639168) +- (0,0.058008)
(256,0.366497) +- (0,0.080541)
(512,0.180427) +- (0,0.028704)
(1024,0.088873) +- (0,0.009250)
(2048,0.043085) +- (0,0.005814)
};
\addplot+[color=rankteal,mark=diamond*,mark size=1.65pt,mark options={fill=white,line width=.8pt},line width=1.05pt,error bars/error bar style={line width=.35pt}] coordinates {
(16,0.887677) +- (0,0.028740)
(32,0.774912) +- (0,0.013099)
(64,0.714048) +- (0,0.012854)
(128,0.683666) +- (0,0.013078)
(256,0.664208) +- (0,0.012824)
(512,0.655153) +- (0,0.016833)
(1024,0.629507) +- (0,0.048837)
(2048,0.549752) +- (0,0.118648)
};
\nextgroupplot[legend to name=rankcltransferlegend,title={(b) Ranking transfer},ylabel={Ranking pairwise accuracy},ymin=.71,ymax=1.01,ytick={.75,.8,.85,.9,.95,1}]
\addplot+[color=rankblue,mark=*,mark size=1.65pt,mark options={fill=white,line width=.8pt},line width=1.05pt,error bars/error bar style={line width=.35pt}] coordinates {
(16,0.745074) +- (0,0.017163)
(32,0.827296) +- (0,0.011984)
(64,0.873231) +- (0,0.006337)
(128,0.910807) +- (0,0.004774)
(256,0.935235) +- (0,0.003699)
(512,0.951630) +- (0,0.003666)
(1024,0.964112) +- (0,0.004124)
(2048,0.971703) +- (0,0.004205)
};
\addlegendentry{$\sigma_3(S)=.9$}
\addplot+[color=rankamber,mark=square*,mark size=1.65pt,mark options={fill=white,line width=.8pt},line width=1.05pt,error bars/error bar style={line width=.35pt}] coordinates {
(16,0.743788) +- (0,0.014016)
(32,0.790190) +- (0,0.009220)
(64,0.819466) +- (0,0.007320)
(128,0.836393) +- (0,0.006516)
(256,0.865413) +- (0,0.011332)
(512,0.902182) +- (0,0.005119)
(1024,0.926676) +- (0,0.004439)
(2048,0.945767) +- (0,0.005168)
};
\addlegendentry{$\sigma_3(S)=.18$}
\addplot+[color=rankteal,mark=diamond*,mark size=1.65pt,mark options={fill=white,line width=.8pt},line width=1.05pt,error bars/error bar style={line width=.35pt}] coordinates {
(16,0.749820) +- (0,0.010348)
(32,0.790755) +- (0,0.008648)
(64,0.818312) +- (0,0.011948)
(128,0.837272) +- (0,0.007431)
(256,0.845341) +- (0,0.011045)
(512,0.853058) +- (0,0.007800)
(1024,0.854819) +- (0,0.007604)
(2048,0.862802) +- (0,0.009058)
};
\addlegendentry{$\sigma_3(S)=.045$}
\addplot+[color=rankgray,dotted,line width=.95pt,mark=none,forget plot] coordinates {(16,0.80946774)(2048,0.80946774)};
\addlegendimage{color=rankgray,dotted,line width=.95pt,mark=none}
\addlegendentry{Rank-only}
\addplot+[color=rankgray,dashed,line width=.95pt,mark=none,forget plot] coordinates {(16,0.98263752)(2048,0.98263752)};
\addlegendimage{color=rankgray,dashed,line width=.95pt,mark=none}
\addlegendentry{Oracle shared subspace}
\end{groupplot}
\node[anchor=south] at ([yshift=3mm]current bounding box.north) {\pgfplotslegendfromname{rankcltransferlegend}};
\end{tikzpicture}
}
\caption{Transfer to ranking, reporting mean and sample standard
deviation over ten replications.  The ranking observation is fixed across the different contrastive sample sizes and singular values within each replication.  \textbf{(Left)} Shared-subspace estimation error. \textbf{(Right)} Ranking pairwise accuracy. Solid curves use shared subspaces estimated from the noisy contrastive score matrix at the indicated $\sigma_3(S)$ values, where $S$ is the noiseless contrastive score matrix.  The dashed and dotted lines in the right panel show oracle shared-subspace and rank-only accuracy, respectively.}
\label{fig:experiment-controlled-transfer}
\end{figure}

\paragraph{Effect of contrastive sample size
and strength of identification.}
We next examine how shared-subspace estimation
affects ranking accuracy using simulated ranking
and contrastive score matrices. In each replication,
we fix the noisy ranking matrix and project it
onto the row and column subspaces estimated from
the noisy contrastive matrix. We vary the effective
contrastive sample size from 16 to 2048, with the
standard deviation of the Gaussian perturbations
proportional to its inverse square root.
To examine the strength of subspace identification,
characterized by $\kappa_{\CL}$ in
Theorem~\ref{thm:joint-sparse-ranking},
we vary the smallest singular value of the
noiseless contrastive matrix $S$ over
$\sigma_3(S)\in\{.9,.18,.045\}$.
We compare the transfer estimator with the
ranking-only and oracle shared-subspace estimators.
Figure~\ref{fig:experiment-controlled-transfer}
reports pairwise accuracy relative to the noiseless
ranking matrix and shared-subspace estimation error,
measured by the sum of squared Frobenius distances
between the estimated and true row and column
projection matrices divided by twice the rank,
over ten replications. The simulation details
are given in
Appendix~\ref{subsec:experiment-controlled-transfer-protocol}.

With $\sigma_3(S)=.9$, the pairwise accuracy
of the transfer estimator increases from
$.75$ to $.97$ as the shared-subspace
estimation error decreases from $.60$ to
$.0047$, compared with $.81$ for the
ranking-only estimator.
With $\sigma_3(S)=.045$, even at effective
contrastive sample size 2048, the subspace
estimation error remains $.55$ and the
pairwise accuracy reaches only $.86$.
At small contrastive sample sizes, transfer
may perform worse than ranking-only estimation.
Consistent with our theory, even under a
correctly specified shared factor structure,
the benefit of transfer depends on both the
amount of contrastive training data and the
strength of identification of the shared
subspaces.

\subsection{Application to GWAS Data}
\label{subsec:experiment-gwas-joint}

We apply \jointcl{} to data from the NHGRI--EBI GWAS
Catalog to examine whether shared representations can
support both reported--background discrimination and
ranking of genetic variants by effect magnitude, and
whether contrastive supervision improves ranking when
ranking information is limited. We further evaluate the
learned representations using independent data from
the Million Veteran Program (MVP).

\paragraph{Data and model training.}
For each trait investigated in a genome-wide association study, we obtain
a set of reported single-nucleotide polymorphisms (SNPs)
with their estimated effects and $p$-values. The trait
serves as the anchor and the reported SNPs as candidates.
Ranking supervision is derived from the relative
magnitudes of the estimated effects, whereas contrastive
supervision distinguishes reported SNPs from background SNPs sampled from the training vocabulary. The original training data contain 510,075 reported associations from 23,318 sets of reported SNPs. After retaining SNPs participating in at least one eligible ranking pair, as defined below, we obtain 237,869 reported associations involving 7,584 distinct traits and 134,964 distinct SNPs. Since a trait may be investigated in multiple studies, these associations constitute 9,277 training samples, each containing a set of reported SNPs for a given trait from a particular study. We use all 9,277 samples for contrastive training ($n_{\CL}=9{,}277$) and vary the number of samples with ranking supervision ($n_{\RCL}$). When all ranking information is used, $n_{\RCL}=n_{\CL}=9{,}277$.
We compare \jointcl{} with the contrastive-only and ranking-only estimators.
All methods use the same filtered associations and initialization.
We construct a binary trait--SNP incidence matrix by counting each distinct reported trait--SNP pair once across studies. We compute the positive pointwise mutual information (PPMI) using the joint and marginal frequencies of traits and SNPs among these pairs. We initialize trait and SNP embeddings using a rank-64 SVD of the resulting PPMI matrix.
Trait embeddings are held fixed while SNP embeddings
are updated during training.

\paragraph{Evaluation criteria.}
Our primary metrics are the C-index for ranking reported
SNPs by effect magnitude and the area under the receiver
operating characteristic curve (AUROC) for distinguishing
reported SNPs from background SNPs. To reduce the impact
of estimation uncertainty on ranking supervision and
evaluation, we restrict ranking comparisons to SNP pairs
for which both associations have $p<5\times10^{-8}$,
the difference in observed effect magnitude exceeds $.2$,
and the association with the larger effect magnitude has
the smaller $p$-value. The effect magnitude is $|\beta|$
or $|\log(\mathrm{OR})|$, as appropriate. The stagewise
ranking loss uses the same pair restrictions. We compute
the C-index within each set of reported SNPs and AUROC
by comparing reported and sampled background occurrences
within each study and trait, averaging each metric across
eligible samples. Predicted-score ties receive half credit.
We additionally report normalized discounted cumulative
gain at rank 10 (NDCG@10), using the observed effect
magnitudes of all mapped reported SNPs, and Recall@10,
the fraction of reported occurrences retrieved among
the ten highest-scoring candidate occurrences.
Details on data processing, initialization, training, and
metric definitions are given in
Appendix~\ref{subsec:experiment-protocol}.
All results are summarized over ten replications.

\paragraph{Joint learning of ranking and discrimination.}
We first examine whether shared representations can support
both learning objectives using all available ranking
supervision. For \jointcl{}, we select the loss weight
$\alpha$ from $\{.50,.75,.90,.97,.99\}$ by maximizing
the sum of the mean C-index and AUROC on held-out GWAS
Catalog data, yielding $\alpha=.75$. We then evaluate
the trained models on data from MVP without further training,
restricting evaluation to traits and SNPs in the training
vocabulary. The results for \jointcl{} on held-out data from
the GWAS Catalog
therefore reflect model selection performance, whereas
data from MVP provide an external evaluation.

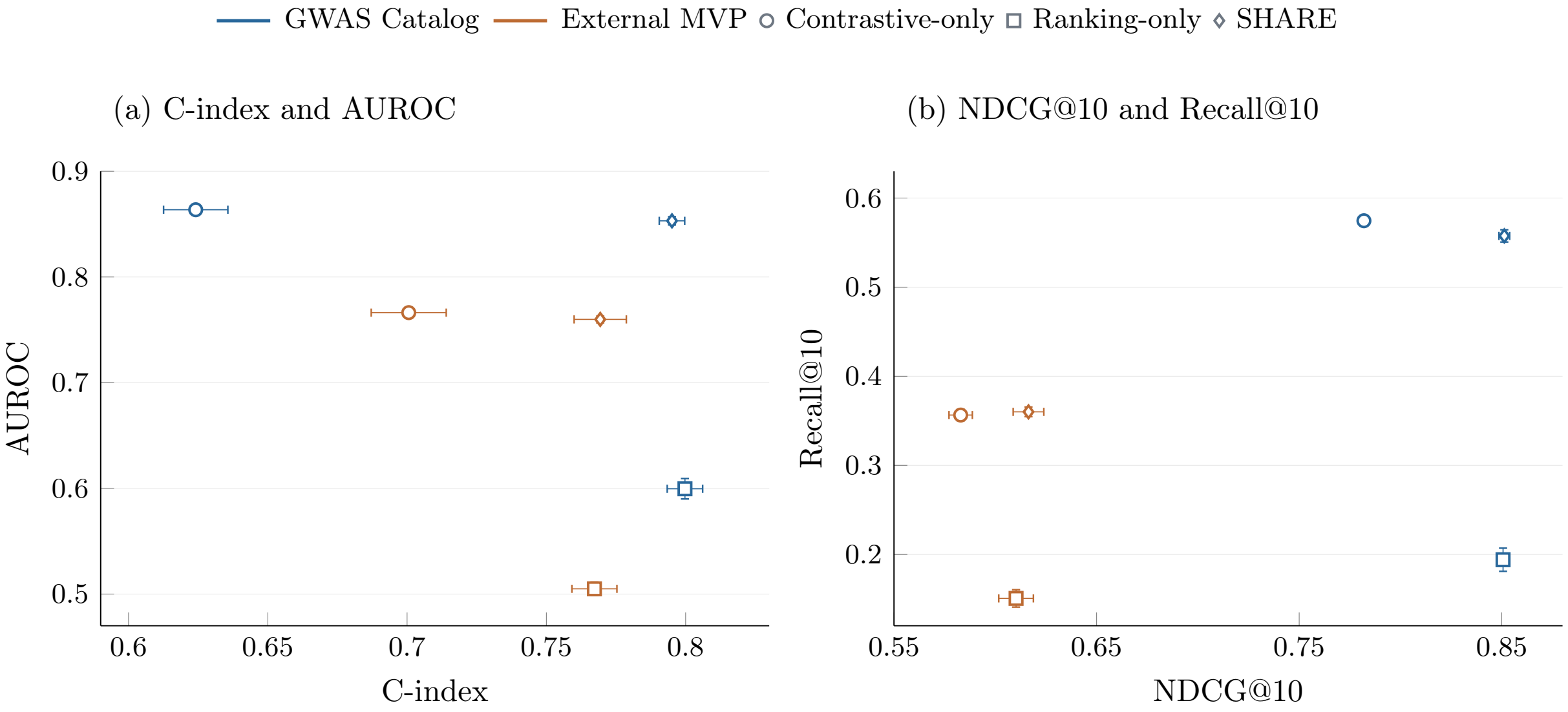
\begin{figure}[!htbp]
\centering
\resizebox{\linewidth}{!}{
\definecolor{rankblue}{HTML}{28679B}
\definecolor{rankamber}{HTML}{BD6B33}
\definecolor{rankgray}{HTML}{6F7883}
\begin{tikzpicture}
\pgfplotsset{share axis/.style={
scale only axis,
grid=major,ymajorgrids,xmajorgrids=false,
grid style={draw=black!10,line width=.2pt},
tick style={black!55},tick label style={font=\footnotesize},
label style={font=\small},
title style={font=\small,at={(0,1.03)},anchor=south west},
axis x line*=bottom,axis y line*=left,
axis line style={line width=.4pt},
error bars/error mark options={rotate=90,mark size=1.3pt,line width=.5pt},
legend style={draw=none,fill=none,font=\footnotesize,column sep=2pt},
}}
\begin{groupplot}[
share axis,group style={group size=2 by 1,horizontal sep=1.4cm},
width=7.5cm,height=5.1cm,
error bars/x dir=both,error bars/x explicit,
error bars/y dir=both,error bars/y explicit,
legend columns=5,
]
\nextgroupplot[title={(a) C-index and AUROC},xlabel={C-index},ylabel={AUROC},xmin=.59,xmax=.83,ymin=.47,ymax=.90,xtick={.6,.65,.7,.75,.8},ytick={.5,.6,.7,.8,.9}]
\addplot+[only marks,color=rankblue,mark=*,mark size=2pt,mark options={fill=white,line width=.8pt},error bars/error bar style={line width=.35pt},forget plot] coordinates {
(0.6241226345,0.8636240253) +- (0.0115390286,0.0025856351)
};
\addplot+[only marks,color=rankblue,mark=square*,mark size=2pt,mark options={fill=white,line width=.8pt},error bars/error bar style={line width=.35pt},forget plot] coordinates {
(0.7997480762,0.5996187861) +- (0.0063590662,0.0096279179)
};
\addplot+[only marks,color=rankblue,mark=diamond*,mark size=2pt,mark options={fill=white,line width=.8pt},error bars/error bar style={line width=.35pt},forget plot] coordinates {
(0.7950963039,0.8531363781) +- (0.0045662246,0.0039071230)
};
\addplot+[only marks,color=rankamber,mark=*,mark size=2pt,mark options={fill=white,line width=.8pt},error bars/error bar style={line width=.35pt},forget plot] coordinates {
(0.7005946551,0.7662701448) +- (0.0134638065,0.0046498392)
};
\addplot+[only marks,color=rankamber,mark=square*,mark size=2pt,mark options={fill=white,line width=.8pt},error bars/error bar style={line width=.35pt},forget plot] coordinates {
(0.7672517504,0.5049403379) +- (0.0080806824,0.0063934548)
};
\addplot+[only marks,color=rankamber,mark=diamond*,mark size=2pt,mark options={fill=white,line width=.8pt},error bars/error bar style={line width=.35pt},forget plot] coordinates {
(0.7693437949,0.7598722217) +- (0.0093701045,0.0032913067)
};
\nextgroupplot[title={(b) NDCG@10 and Recall@10},xlabel={NDCG@10},ylabel={Recall@10},xmin=.55,xmax=.88,ymin=.12,ymax=.63,xtick={.55,.65,.75,.85},ytick={.2,.3,.4,.5,.6},legend to name=sharejointlegend]
\addplot+[only marks,color=rankblue,mark=*,mark size=2pt,mark options={fill=white,line width=.8pt},error bars/error bar style={line width=.35pt},forget plot] coordinates {
(0.7819585608,0.5745241183) +- (0.0022698373,0.0059199195)
};
\addplot+[only marks,color=rankblue,mark=square*,mark size=2pt,mark options={fill=white,line width=.8pt},error bars/error bar style={line width=.35pt},forget plot] coordinates {
(0.8506349754,0.1940992462) +- (0.0024151690,0.0129949089)
};
\addplot+[only marks,color=rankblue,mark=diamond*,mark size=2pt,mark options={fill=white,line width=.8pt},error bars/error bar style={line width=.35pt},forget plot] coordinates {
(0.8512538464,0.5575248734) +- (0.0026440401,0.0069176719)
};
\addplot+[only marks,color=rankamber,mark=*,mark size=2pt,mark options={fill=white,line width=.8pt},error bars/error bar style={line width=.35pt},forget plot] coordinates {
(0.5829131105,0.3564496981) +- (0.0057688984,0.0063924633)
};
\addplot+[only marks,color=rankamber,mark=square*,mark size=2pt,mark options={fill=white,line width=.8pt},error bars/error bar style={line width=.35pt},forget plot] coordinates {
(0.6102531117,0.1506849100) +- (0.0085534276,0.0097510953)
};
\addplot+[only marks,color=rankamber,mark=diamond*,mark size=2pt,mark options={fill=white,line width=.8pt},error bars/error bar style={line width=.35pt},forget plot] coordinates {
(0.6163886144,0.3600553292) +- (0.0075635581,0.0053964765)
};
\addlegendimage{color=rankblue,line width=1.05pt,mark=none}
\addlegendentry{GWAS Catalog}
\addlegendimage{color=rankamber,line width=1.05pt,mark=none}
\addlegendentry{External MVP}
\addlegendimage{only marks,color=rankgray,mark=*,mark size=2pt,mark options={fill=white,line width=.8pt}}
\addlegendentry{Contrastive-only}
\addlegendimage{only marks,color=rankgray,mark=square*,mark size=2pt,mark options={fill=white,line width=.8pt}}
\addlegendentry{Ranking-only}
\addlegendimage{only marks,color=rankgray,mark=diamond*,mark size=2pt,mark options={fill=white,line width=.8pt}}
\addlegendentry{SHARE}
\end{groupplot}
\node[anchor=south] at ([yshift=3mm]current bounding box.north) {\pgfplotslegendfromname{sharejointlegend}};
\end{tikzpicture}}
\caption{Joint performance in ranking and reported--background
 discrimination on held-out data from the GWAS Catalog and
 external data from MVP. Panel (a) compares C-index and AUROC, and panel (b)
 compares NDCG@10 and Recall@10. Colors distinguish data
 sources and marker shapes distinguish estimators. Points
 represent means, and horizontal and vertical error bars
 indicate the corresponding sample standard deviations
 over ten replications. The loss weight
 $\alpha=.75$ for \jointcl{} is selected on held-out data
 from the GWAS Catalog and held fixed for evaluation on data
 from MVP.}
\label{fig:experiment-gwas-mvp-method-bars}
\end{figure}

As shown in Figure~\ref{fig:experiment-gwas-mvp-method-bars},
the contrastive-only and ranking-only estimators perform
well on their respective tasks but considerably worse on
the other task. On data from the GWAS Catalog, \jointcl{}
achieves ranking accuracy comparable to that of the
ranking-only estimator while retaining most of the
discriminatory ability of the contrastive-only estimator.
We observe similar patterns in data from MVP, where \jointcl{}
improves the C-index of the contrastive-only estimator
from $.701$ to $.769$ and the AUROC of the ranking-only
estimator from $.505$ to $.760$. On both datasets,
\jointcl{} also achieves NDCG@10 comparable to or
higher than that of the ranking-only estimator, with
Recall@10 close to that of the contrastive-only estimator.
These findings suggest that shared representations can
support both tasks in an independent data source.

Complete numerical results, including average precision
(AP) on data from the GWAS Catalog, are reported in
Table~\ref{tab:experiment-secondary-metrics}. Sensitivity
to the choice of background SNPs is examined in
Appendix~\ref{subsec:experiment-mvp-strong-weak}.

Figure~\ref{fig:experiment-mvp-paired-cosine} in the Appendix
shows that even among SNPs with similar contrastive score
percentiles, the ranking-only score percentiles vary
substantially, with higher percentiles generally corresponding
to larger effect magnitudes.

\paragraph{Benefits of contrastive supervision with limited
ranking information.}
We next examine whether contrastive supervision improves
ranking when ranking information is limited. We vary the
number of training samples with ranking supervision,
$n_{\RCL}\in\{100,250,500,1000,2000,4000,9277\}$,
while retaining contrastive supervision for all
$n_{\CL}=9{,}277$ training samples. The ranking samples
are nested subsets of the contrastive sample. For each
$n_{\RCL}$, we select $\alpha$ from the same grid by
maximizing the mean C-index on validation data from the
GWAS Catalog. We compare \jointcl{} with ranking-only
estimation on disjoint test samples from the GWAS Catalog and
independent data from MVP. Both methods use the same PPMI
initialization constructed from the full filtered
training data.

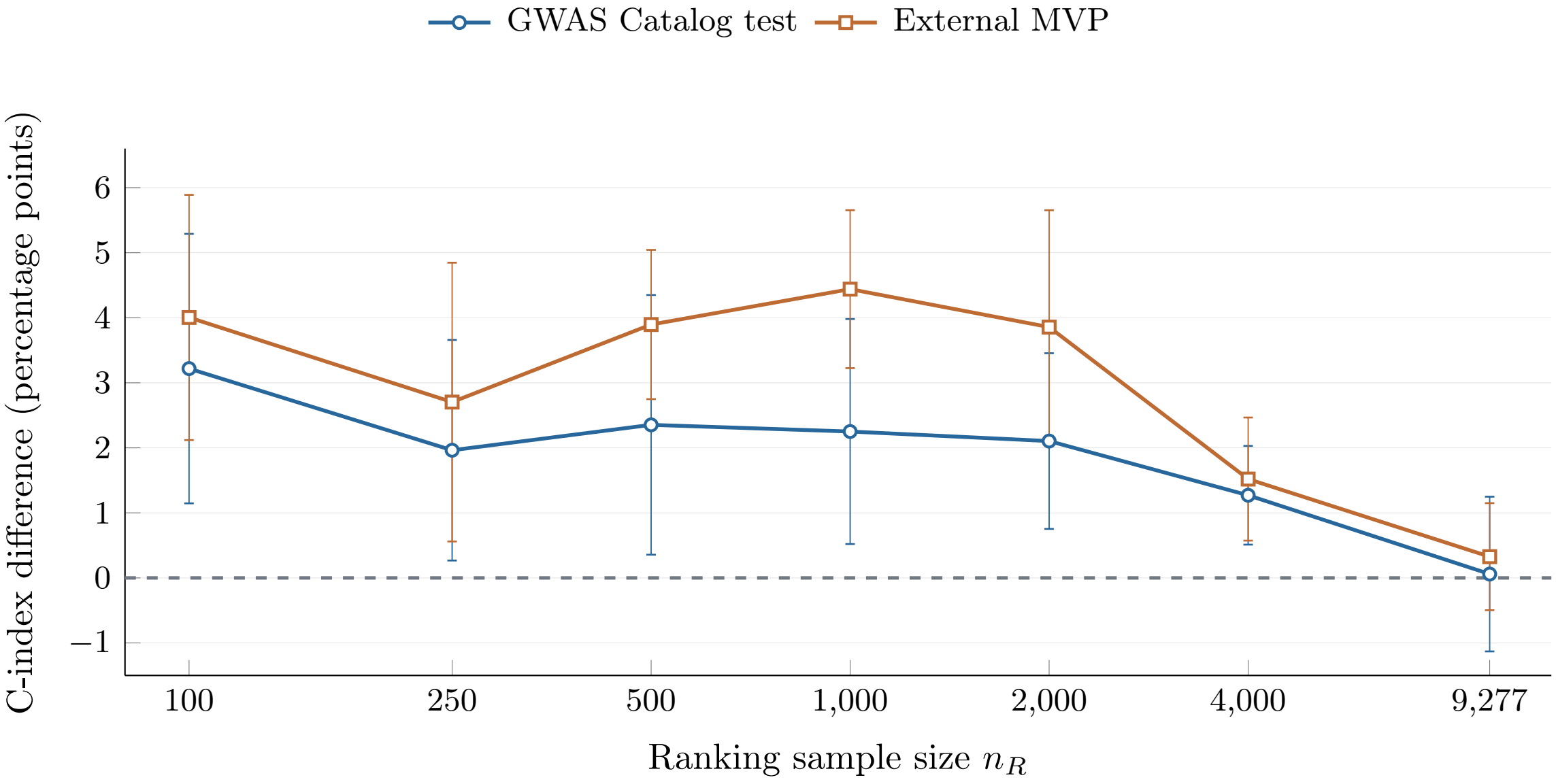
\begin{figure}[!htbp]
\centering
\resizebox{.95\linewidth}{!}{
\definecolor{rankblue}{HTML}{28679B}
\definecolor{rankamber}{HTML}{BD6B33}
\definecolor{rankgray}{HTML}{6F7883}
\begin{tikzpicture}
\pgfplotsset{share axis/.style={
scale only axis,
grid=major,ymajorgrids,xmajorgrids=false,
grid style={draw=black!10,line width=.2pt},
tick style={black!55},tick label style={font=\footnotesize},
label style={font=\small},
title style={font=\small,at={(0,1.03)},anchor=south west},
axis x line*=bottom,axis y line*=left,
axis line style={line width=.4pt},
error bars/error mark options={rotate=90,mark size=1.3pt,line width=.5pt},
legend style={draw=none,fill=none,font=\footnotesize,column sep=2pt},
}}
\begin{axis}[
share axis,width=13.8cm,height=5.1cm,
xmode=log,xmin=80,xmax=11500,
xtick={100,250,500,1000,2000,4000,9277},
xticklabels={100,250,500,1{,}000,2{,}000,4{,}000,9{,}277},
xlabel={Ranking sample size $n_R$},ylabel={C-index difference (percentage points)},
ymin=-1.5,ymax=6.6,ytick={-1,0,1,2,3,4,5,6},
error bars/y dir=both,error bars/y explicit,
legend columns=2,legend to name=sharetransferlegend,
]
\addplot+[color=rankgray,dashed,line width=.95pt,mark=none,forget plot] coordinates {(80,0)(11500,0)};
\addplot+[color=rankblue,mark=*,mark size=1.65pt,mark options={fill=white,line width=.8pt},line width=1.05pt,error bars/error bar style={line width=.35pt}] coordinates {
(100,3.2181873372) +- (0,2.0719924500)
(250,1.9629769371) +- (0,1.6956698930)
(500,2.3531689506) +- (0,1.9963165164)
(1000,2.2507041322) +- (0,1.7299740665)
(2000,2.1040309261) +- (0,1.3507830873)
(4000,1.2704960718) +- (0,0.7588378720)
(9277,0.0592927790) +- (0,1.1894522020)
};
\addlegendentry{GWAS Catalog test}
\addplot+[color=rankamber,mark=square*,mark size=1.65pt,mark options={fill=white,line width=.8pt},line width=1.05pt,error bars/error bar style={line width=.35pt}] coordinates {
(100,4.0042721090) +- (0,1.8850137105)
(250,2.7034152457) +- (0,2.1430974563)
(500,3.8957355599) +- (0,1.1472978887)
(1000,4.4398351202) +- (0,1.2145602360)
(2000,3.8563965258) +- (0,1.7974747339)
(4000,1.5196341966) +- (0,0.9464303179)
(9277,0.3264668939) +- (0,0.8231144032)
};
\addlegendentry{External MVP}
\end{axis}
\node[anchor=south] at ([yshift=3mm]current bounding box.north) {\pgfplotslegendfromname{sharetransferlegend}};
\end{tikzpicture}}
\caption{Benefits of contrastive supervision for ranking.
Differences in C-index (\jointcl{} minus ranking-only)
on test data from the GWAS Catalog and external data from MVP as the
number of training samples with ranking supervision varies.
Contrastive supervision is available for all 9,277 training
samples. The loss weight is selected separately for each
ranking sample size using validation data from the GWAS Catalog.
Points and error bars show means and sample standard
deviations of paired differences over ten replications.
The horizontal axis is logarithmic; positive differences
favor \jointcl{}.}
\label{fig:experiment-ranking-availability}
\end{figure}

Figure~\ref{fig:experiment-ranking-availability} shows
that incorporating contrastive supervision improves the
mean C-index at all seven ranking sample sizes in both
datasets, with larger gains when ranking supervision is
limited. With at most 2,000 training samples with ranking
supervision, \jointcl{} improves the mean C-index by
2.0--3.2 percentage points on test data from the GWAS Catalog and
2.7--4.4 percentage points on data from MVP. The improvements
become much smaller when ranking supervision is available
for all training samples.

These improvements are relatively robust to the choice
of loss weight: for $n_{\RCL}\leq2{,}000$, the mean
C-index improves for all five loss weights considered on
both datasets. On MVP, a fixed weight of $\alpha=.75$
improves the mean C-index and NDCG@10 over ranking-only
estimation at all seven sample sizes, whereas sample-size
weighting does not consistently improve either metric.
These findings suggest that assigning greater weight to
ranking supervision can be beneficial in finite samples.
Detailed comparisons are given in
Appendix~\ref{subsec:experiment-ranking-availability-protocol}.

\section{Discussion}
\label{sec:discussion}

In this paper, we have studied the use of contrastive training data for ranking when ranking supervision is scarce. We have shown that the contrastive and ranking losses may induce different population orderings even when the two population scores share the same underlying features. Motivated by this observation, we have proposed \jointcl{}, which learns shared representations with task-specific heads. Under suitable structural and sample-size conditions, we have shown that additional contrastive data improve the estimation of the shared features, leading to a faster C-index convergence rate than that for ranking-only estimation. We have further established minimax optimality up to logarithmic factors. Our numerical studies demonstrate that the shared representations can support both ranking and positive-negative discrimination and that incorporating contrastive supervision can substantially improve ranking especially when ranking information is limited. These benefits are observed both within and across data sources.

Our theoretical analysis assumes that the contrastive population score identifies all directions in the shared representations. Directions specific to the ranking objective must be estimated from the ranking data alone, potentially reducing the benefit of transfer. The framework accommodates different types of anchors and candidates, but our theory assumes that both objectives share the same factor maps. Moreover, the ranking and contrastive training samples may overlap in practice, with dependence among observations both within and across samples. Extending our theoretical analysis to accommodate partially shared representations and more complex sampling structures warrants further investigation.

Although \jointcl{} uses task-specific scoring functions to accommodate differences in the population targets, an alternative is to jointly minimize the two losses using a common score. When the population orderings are largely aligned, a common score may provide a reasonable compromise between ranking and discrimination while reducing model complexity. Even when the population orderings differ, the reduction in estimation variability from imposing a common score may outweigh the approximation error introduced by this restriction. Characterizing the population target of such a joint estimator, its dependence on the loss weight, and the conditions under which a common score is preferable to task-specific scores warrants further theoretical investigation.

Whether incorporating ranking supervision mitigates information loss in contrastive representation learning when the contrastive loss is nearly saturated remains a question for future work.

These considerations have broader implications for biomedical representation learning, where the usefulness of learned representations often depends not only on whether two entities are related but also on the nature and strength of their relationships. Incorporating quantitative or ordinal information about these relationships into contrastive learning may yield representations that are more informative for downstream scientific investigations. Understanding how different forms of supervision jointly shape the geometry and generalizability of learned representations is an important direction for future research.

\setstretch{1.1}

\bibliographystyle{abbrvnat}
\bibliography{main}

\end{document}